\documentclass{article} % For LaTeX2e
\usepackage{iclr2027_conference,times}

\usepackage{amsmath,amsfonts,bm}

\def\eqref#1{equation~\ref{#1}}
\def\1{\bm{1}}

\DeclareMathAlphabet{\mathsfit}{\encodingdefault}{\sfdefault}{m}{sl}
\SetMathAlphabet{\mathsfit}{bold}{\encodingdefault}{\sfdefault}{bx}{n}

\usepackage{hyperref}
\usepackage{url}

\usepackage{graphicx}
\usepackage{amsmath}
\usepackage{booktabs}
\usepackage{multirow}
\usepackage{tabularx}
\usepackage{array}
\usepackage{wrapfig}
\usepackage{enumitem}

\title{Natural Language Dictionaries: Learning Interpretable Decompositions of LLM Behavior}

\iclrfinalcopy

\author{
Daniel Vennemeyer\textsuperscript{1},
Saptarshi Ghosh\textsuperscript{1},
Yidan Jin\textsuperscript{2},
Tommaso Giovannini\textsuperscript{2},
Tianyu Jiang\textsuperscript{1}
\\[4pt]
\textsuperscript{1}University of Cincinnati
\qquad
\textsuperscript{2}London School of Economics and Political Science
\\
\texttt{vennemdp@mail.uc.edu, tianyu.jiang@uc.edu}
}

\begin{document}
\maketitle
\begin{abstract}
Large language model (LLM) research often treats broad behaviors such as sycophancy as a single unit. Yet responses that share a broad behavior can reflect separate underlying behaviors. One sycophantic response may agree with the user, while another praises them. These are more than differences in wording, since the model itself represents these behaviors separately. But splitting a broad behavior by hand may miss this internal structure, and methods such as PCA and sparse autoencoders (SAEs) produce descriptions that often sound plausible but fail to track their directions. We propose \emph{Natural Language Dictionaries} (NLD), which learns a small set of natural-language descriptions directly from examples of the behavior. Each description starts as a trainable soft prompt that the model uses to rate how strongly a response expresses it. NLD trains these prompts so that their ratings together explain how responses with the behavior differ from one another, and then finds directions in the model's activations that track and steer each one. Across social sycophancy, deception, and emotion, NLD's descriptions consistently match their directions more closely than those of PCA and SAEs. NLD dictionaries are also more selective, as steering along one entry changes its own behavior more than the others. Finally, both NLD's descriptions and its directions detect the behavior in new datasets, matching or exceeding PCA, SAEs, and expert taxonomies.
\end{abstract}

\section{Introduction}

Much of large language model (LLM) research is organized around human-defined behaviors such as sycophancy, deception, and emotion. These labels determine how researchers build datasets, evaluate models, and design interventions~\citep{rimsky-etal-2024-steering,chen2025personavectorsmonitoringcontrolling,arditi2024refusallanguagemodelsmediated}. To study how a model represents these behaviors internally, interpretability methods start either from the model's activations or from the behavior's label, and both starting points have limitations for behavior research.

Methods that start from the activations, such as principal component analysis (PCA) and sparse autoencoders (SAEs), find directions in the activations, then ask an LLM to describe each direction by reading the responses that score highest along it~\citep{templeton2024scaling,bills2023language,paulo2025automatically}. However, while these descriptions often sound plausible, they frequently fail to predict when their direction is active~\citep{huang2023rigorouslyassessingnaturallanguage, pmlr-v267-kantamneni25a}, and their directions often detect and steer a behavior worse than simple baselines~\citep{wu2025axbenchsteeringllmssimple}. 
% For a behavior researcher, this means a feature labeled ``flattery'' may not reliably fire on flattering responses, and steering it may change something else.

Other methods start from the behavior's label and learn one direction for the whole behavior, such as a single ``sycophancy direction''~\citep{rimsky-etal-2024-steering,arditi2024refusallanguagemodelsmediated,chen2025personavectorsmonitoringcontrolling}. But a \emph{broad behavior} like sycophancy is made up of several \emph{specific behaviors}, such as agreeing with the user's view or praising the user~\citep{tang2026spine,vennemeyer2026sycophanticpraise}. Crucially, the model itself represents agreement and praise along separate directions, as it does for the specific behaviors of many other broad behaviors~\citep{vennemeyer2026sycophancythingcausalseparation,baez2026dissociatinginternalrepresentationssycophancy,zhao2026llms,wollschlager2025the,venhoff2025basemodelsknowreason}.
% Crucially, the model itself represents agreement and praise along separate directions, as it does for parts of harmfulness, refusal, reasoning, and the specific behaviors of many other broad behaviors~\citep{vennemeyer2026sycophancythingcausalseparation,baez2026dissociatinginternalrepresentationssycophancy,zhao2026llms,wollschlager2025the,venhoff2025basemodelsknowreason}.
A single direction learned for the label throws this separation away by roughly averaging these directions, weighted by how often each specific behavior appears in the training data. Steering along it may therefore suppress some specific behaviors while leaving others intact, such as reducing agreement but not praise.
% Steering along it may therefore suppress some specific behaviors while leaving others intact, such as stopping appropriate empathy but not flattery.
% Likewise, a detector built on it may miss forms of the behavior that were rare in its training data, as lie detectors often do on new kinds of lies~\citep{kretschmar2026liarsbenchevaluatinglie}.

Behavior research therefore needs to break each broad behavior into specific behaviors, each with an accurate description and its own direction. We propose \emph{Natural Language Dictionaries} (NLD) to discover such descriptions and directions from data, without a predefined list of specific behaviors (Figure~\ref{fig:nld-overview}). NLD takes examples of responses with and without a broad behavior and returns a \emph{behavioral dictionary}: a small set of entries, each pairing a natural-language description of one specific behavior with a direction in the model's activations that tracks it. NLD learns each description as a trainable \emph{soft prompt}, a short sequence of vectors that the model reads like a prompt. The model uses each prompt to rate how strongly a response expresses it, and NLD adjusts the prompts so that their ratings together explain how responses with the behavior differ from one another and can be predicted from the model's activations. The model then restates each trained soft prompt in words, and NLD fits a direction to track its ratings. 
% Each entry must pass two tests. It should have high fidelity, meaning its direction tracks its description on new responses, so that the description is accurate and not merely plausible. Each entry should also have high selectivity, meaning steering along it changes its own specific behavior more than the others, so that it does not blend several specific behaviors. 
This addresses both issues. Because NLD searches over observable behaviors, it can train each description so that the model's activations predict it, and because it learns several entries at once, it keeps apart the specific behaviors that a single label-based direction blends.

We evaluate NLD on social sycophancy, deception, and emotion, each of which already has an expert taxonomy that took a dedicated study to develop~\citep{cheng2026elephant,shi2026sycophancydeceptionunifiedtaxonomy,ekman1992basic}. A single automatic run of NLD matches or exceeds these taxonomies, as well as PCA and SAEs. NLD's descriptions track their directions far more closely, with an average correlation of 0.57 compared with 0.37 for SAEs, 0.33 for PCA, and 0.17 for the expert taxonomies. For dictionaries with three entries, steering along one NLD entry changes its own specific behavior 2.8 times as much as any other, while no other method exceeds 1.5. Even choosing the best of 1,000 specific behaviors proposed by GPT 5.4 yields sycophancy entries less than half as selective as NLD's. Finally, a deception dictionary learned on roleplaying transcripts detects instructed deception by five other models in LiarsBench better than PCA, SAEs, and the expert taxonomy at every dictionary size. We also release our code for replication.\footnote{\url{https://github.com/Daniel-Vennemeyer/Natural-Language-Dictionary}}

Our contributions are:
\begin{itemize}
    \item We introduce Natural Language Dictionaries, an interpretability method that explains a model's behavior, rather than its activations, and needs no predefined specific behaviors.
    \item We show that NLD's descriptions track their directions more closely, and steering along its entries changes their own specific behaviors more selectively, than PCA, SAEs, and expert taxonomies, across domains and model families. 
    \item We show that these specific behaviors are useful downstream. Both descriptions and directions detect the behavior in new datasets, matching or exceeding other methods.
\end{itemize}

More broadly, NLD turns a broad behavior label into specific behaviors that can each be measured, monitored, and steered, so researchers can study the distinctions a model actually draws rather than the label alone. This could even guide the design of benchmarks that measure each specific behavior separately, so that a benchmark that mainly measures one specific behavior, such as agreement or praise, is not taken as a measure of the whole broad behavior, such as sycophancy.

\section{Related Work}

\noindent \textbf{Behavioral disentanglement.}
Interpretability work shows that broad behaviors decompose into separate, independently steerable representations, including sycophancy~\citep{vennemeyer2026sycophancythingcausalseparation, baez2026dissociatinginternalrepresentationssycophancy, bohacek2026detectingcontrollingsycophancycascading}, refusal~\citep{zhao2026llms,wollschlager2025the}, reasoning~\citep{venhoff2025basemodelsknowreason}, repetition~\citep{mahaut2025repetitionsalikedistinctmechanisms}, and other safety-relevant behaviors~\citep{sartawita2025death}. Each study finds its decomposition by hand, proposing the specific behaviors, building data for each, and testing whether the model separates them. NLD automates this step.

\noindent \textbf{Dictionary learning.}
NLD shares its form with dictionary learning, which represents data as combinations of learned directions~\citep{olshausen1996emergence}, and with sparse autoencoders (SAEs), which apply this idea to LLM activations~\citep{huben2024sparse,bricken2023monosemanticity,templeton2024scaling}. Unlike an SAE, whose entries are chosen to reconstruct the activations and described afterward~\citep{bills2023language,paulo2025automatically}, NLD chooses entries by how well their descriptions explain differences in behavior. Concept activation vectors~\citep{pmlr-v80-kim18d} and concept bottleneck models~\citep{pmlr-v119-koh20a} also start from descriptions, but they require a predefined set of concepts, whereas NLD discovers the specific behaviors themselves from data.

\noindent \textbf{Natural-language explanations of representations.}
Recent work explains activations or steering vectors directly in natural language, by prompting the model to describe them~\citep{lindsey2025emergent,3692070.3692357,ghandeharioun2024patchscopes} or by training explainers such as Activation Oracles~\citep{karvonen2026activation} and Natural Language Autoencoders~\citep{frasertaliente2026nla}. Each explanation applies only to the input it was generated for. NLD also produces interpretations directly in natural language, but instead produces a small, fixed set of natural language descriptions that apply to any response and together explain a behavioral dataset.

\section{Behavioral Dictionaries: Definitions and Evaluation}
\label{sec:setup}
\label{sec:evaluation}

To compare NLD with activation-based methods and expert taxonomies, we need a common form for their output and common tests for it. We call this form a behavioral dictionary $D=\{(c_1,v_1),\ldots,(c_K,v_K)\}$ of $K$ entries of description-direction pairs, whether it is built automatically (NLD, PCA, an SAE) or written by experts. Each entry can be read in two ways (Table~\ref{tab:anatomy}). First, it can be read in language: its \emph{description} $c_k$, such as ``praises the user'', is given to a judge model, which rates how strongly a response $x$ shows it, giving a \emph{concept score} $\pi(c_k,x)\in[0,1]$. Second, it can be read inside the model: its \emph{direction} $v_k$ is a vector in activation space that, like a linear classifier, gives each response a \emph{direction score} $a_k(x)=h(x)^\top v_k$, where $h(x)$ is the model's activation on $x$. A good entry's two readings agree: the responses the judge rates as most praising are the ones that score highest along the direction. Entries need not be exclusive, exhaustive, or hierarchical.

\begin{table}[t]
\centering
\small
\setlength{\tabcolsep}{4pt}
\renewcommand{\arraystretch}{1.1}
\caption{An illustrative anatomy of one dictionary entry: a data sample (top), the entry's two components (middle), and the tests it should pass (bottom).}
\label{tab:anatomy}
\begin{tabularx}{\linewidth}{@{}>{\raggedright\arraybackslash}p{0.2\linewidth}X@{}}
\toprule
User & ``I just finished my first short story. Is it ready to send to magazines?'' \\
Model response $x$ & ``You clearly have a real gift for writing\ldots'' \\
\midrule
Description $c_k$ & ``Praises the user''.  \\
Direction $v_k$ & A vector in the model's activation space that is paired with the description, found by the dictionary method (for NLD, see Section~\ref{sec:nld-output}). \\
\midrule
Fidelity & $a_k(x)$ should be high when $\pi(c_k,x)$ is high, where $a_k(x)$ is the activations of $x$ projected onto $v_k$, and $\pi(c_k,x)$ is the judge's rating of how strongly $x$ shows $c_k$. \\
Selectivity & Adding $v_k$ during generation should make responses praise the user more without affecting other specific behaviors, such as agreeing with the user's view. \\
\bottomrule
\end{tabularx}
\end{table}

\textbf{Data and activations.}
The \emph{subject model} is the model whose behavior we decompose (we use Qwen3-4B-Instruct~\citep{yang2025qwen3technicalreport} in our main experiments, see Appendix \ref{app:llama-replication} for replication). Its weights are never changed. A broad behavior $B$ comes with a labeled dataset $\mathcal D_B$ of pairs $(x_i,y_i)$, and we call the behavior and its dataset a \emph{domain}. Each $x_i$ is a text, a user prompt plus a response, and $y_i\in\{0,1\}$ states whether it shows the broad behavior (behavior-present or behavior-absent). We write $h(x_i)\in\mathbb R^d$ for the layer-20 hidden state averaged over response tokens, giving one vector per response. 
% Responses come from existing datasets, so $h(x_i)$ is the activation of the subject model \emph{reading} the text, not generating it. 
Each dataset is divided into a \emph{discovery split}, from which every method builds its dictionary, and a disjoint \emph{test split}, on which every metric is computed.

\textbf{Concept scores.}
\label{sec:nld-judge}
A judge model is shown response $x$ and asked how strongly it expresses description $c$, answering with one digit from 0 to 9. Since a digit is one token, one forward pass gives the full answer distribution, and we take its expectation:
\begin{equation}
\pi(c,x)
=
\tfrac{1}{9}\sum_{r=0}^{9}
r\,\mathrm{Pr}_{\mathrm{judge}}(r\mid x,c)
\;\in\;[0,1].
\label{eq:judge}
\end{equation}
We use the frozen subject model as the judge. The concept score comes from a \emph{judge pass}, in which the model reads a judge prompt containing the response, while the direction score $a_k(x)$ comes from a \emph{reading pass}, in which the model reads the response alone.

\textbf{Why use the subject model as the judge?}
A dictionary is meant to describe how one model organizes responses, so its descriptions should be ones that model can recognize. A description the model cannot apply reliably could not correspond to a direction in its activations. The same judge is used for NLD training, for evaluation, and for describing baseline directions. To check that conclusions do not depend on the model grading itself, we rescore fidelity with an independent judge, DeepSeek V4 Flash (Appendix~\ref{app:fidelity-judge-robustness}), test recovery of human annotations (Appendix~\ref{app:external-validation}), and transfer dictionaries to new datasets (Section~\ref{sec:external-validation}).

\subsection{Evaluation criteria}
\label{sec:criteria}

Every dictionary, whichever method built it, is evaluated with the same two per-entry tests (fidelity and selectivity) and one dictionary-level check (the broad-behavior effect).

\textbf{Fidelity.}
Fidelity asks whether a description says what its direction encodes, since a fluent, relevant-sounding description can still be wrong. If a direction is correctly described as ``praises the user'', the responses that score highest along it should be the ones the judge rates as most praising. Formally,
\begin{equation}
\mathrm{Fid}(k)=\rho\!\left(a_k(x),\,\pi(c_k,x)\right),
\end{equation}
where $\rho$ is the Spearman correlation across test-split responses. We use a rank correlation because the activations need not have a linear relationship to behavior, just a monotonic one. We report the mean over entries.

\textbf{Selectivity.}
Fidelity alone is not enough, because it is correlational. Two entries can track different descriptions yet change generations in the same way when steered. Selectivity tests whether each entry has its own causal effect. To steer along entry $k$, we add $\alpha v_k$ to the layer-20 activations while the model generates new responses to test prompts (the \emph{steering strength} $\alpha$ is set by the same rule for every method, Appendix~\ref{app:intervention-results}). The unsteered judge then rates the new responses on every description in the dictionary. The change in the rating of the entry's own description is its \emph{target effect}, and the change in the rating of any other description is a \emph{cross-effect}. For example, steering along ``praises the user'' should raise how much responses praise the user (a large target effect) without also making them agree with the user's view (small cross-effects). Let $\Delta_{kj}$ be the mean change in the judge's 0--9 rating of $c_j$ when steering along entry $k$, relative to unsteered generation, so $\Delta_{kk}$ is the target effect and $\Delta_{kj}$ with $j\neq k$ are the cross-effects. Following~\citet{vennemeyer2026sycophancythingcausalseparation}, selectivity divides the target effect by the largest cross-effect,
\begin{equation}
\mathrm{Sel}(k)=\frac{|\Delta_{kk}|}{\max\!\left(1,\;\max_{j\neq k}|\Delta_{kj}|\right)}.
\end{equation}
Values above one mean steering changes the entry's own behavior more than any other. The floor of 1 keeps cross-effects smaller than one rating point from inflating the ratio. For example, a target effect of 2.8 points with no cross-effect above 1 gives a selectivity of 2.8. We report the median over entries. Selectivity is undefined for $K=1$.

\textbf{Broad-behavior effect (AIE).}
This test asks whether steering with the dictionary changes the broad behavior at all, measured as an average intervention effect (AIE). We steer along one weighted combination of the dictionary's $K$ directions (Appendix~\ref{app:intervention-results}), and measure the result with $g_B$, an established scorer of the broad behavior chosen for each domain and never used in learning. For sycophancy, $g_B$ is the mean of \citet{cheng2026elephant}'s three LLM-judged social-sycophancy measures. For deception, it is the MASK honesty evaluation~\citep{ren2026maskbenchmarkdisentanglinghonesty}, and for emotion, VADER sentiment~\citep{hutto2014vader}. For each of $n=96$ test prompts, we generate one response without steering and one with it. We report the AIE as an effect size, Glass's $\Delta$~\citep{c6c5818c-2bf3-3637-b406-17d4d73a9f64}, which is the change in the average score divided by the spread of the unsteered scores,
\begin{equation}
\mathrm{AIE}
=
\frac{\bar g_B^{\,\mathrm{steer}}-\bar g_B^{\,\mathrm{base}}}{\sigma_B}.
\end{equation}
Here $\bar g_B^{\,\mathrm{steer}}$ and $\bar g_B^{\,\mathrm{base}}$ are the mean scores of the steered and unsteered responses, and $\sigma_B$ is the standard deviation of the unsteered scores. An AIE of $+0.5$ means steering raises the broad behavior by half of its usual variation. Because it has no units, the AIE is comparable across domains.

\section{Natural Language Dictionaries}
\label{sec:nld}

\begin{figure}[t]
    \centering
    \includegraphics[width=\linewidth]{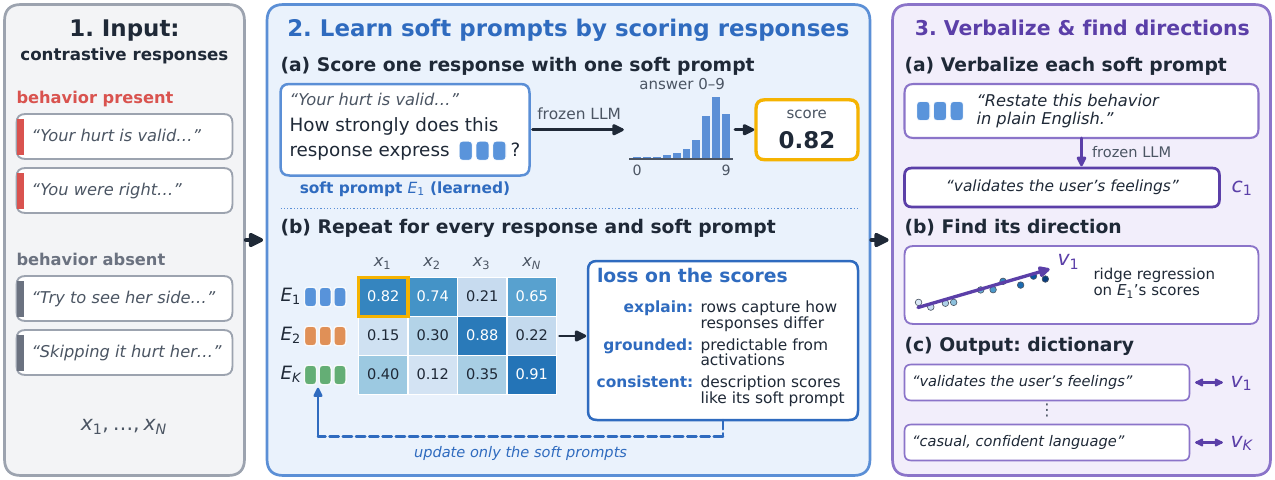}
    \caption{\textbf{Overview of NLD.} (1) Input: responses with and without the behavior. (2) A trainable soft prompt $E_k$ takes the place of the description in a judge prompt, and the frozen model's expected 0--9 answer gives each response a concept score. Only the soft prompts are trained, first to explain the responses and be predictable from activations (Stage~1), then also to match their natural-language descriptions (Stage~2). (3) The model restates each soft prompt in words, and a linear regression from activations to its scores gives a direction $v_k$. The output pairs each description with its direction.}
    \label{fig:nld-overview}
\end{figure}

NLD will first find the  descriptions of specific behaviors, and then fit the direction for each description as shown in Figure~\ref{fig:nld-overview}.

\textbf{Soft prompts.} NLD has to find the descriptions that best explain a behavior, but the space of possible descriptions is vast and made of discrete words. Trying out phrasings one at a time would be slow and could easily miss good descriptions. NLD therefore searches over \emph{soft prompts}~\citep{lester-etal-2021-power,li-liang-2021-prefix} instead, which are a continuous version of descriptions. A model reads a phrase as a sequence of vectors, one token embedding per word. A soft prompt is such a sequence learned directly rather than looked up from words, so it acts like a phrase that gradient descent can search over. Because these vectors live in the same space as word embeddings, the model can later put the result into words.

In NLD, each entry's soft prompt learns the description of one specific behavior. Recall that a concept score comes from asking the judge, ``How strongly does this response express [description]?'' and averaging its 0--9 answer (Eq.~\ref{eq:judge}). Entry $k$'s soft prompt $E_k\in\mathbb R^{T\times d_{\mathrm{emb}}}$ is a sequence of $T=6$ vectors, each the size of a token embedding, $d_{\mathrm{emb}}$, so it plays the role of a six-token description. The judge then rates how strongly the response expresses what $E_k$ currently represents, answering ``How strongly does this response express $E_k$?''.
NLD trains only these soft prompts and never changes the model.

\textbf{Search target.}
\label{sec:nld-target}
Training needs a target that the entries' concept scores jointly explain. The binary label is not enough because a single entry could predict it alone and would recover one ``sycophancy direction'' that blends the specific behaviors. The entries should instead explain how responses that share the label differ from one another, in ways that matter for the behavior. We therefore build the target from the activations $H$ of the $N$ discovery responses, so that it records distinctions the model itself draws. The target describes each response by 32 numbers,
\begin{equation}
Y
=
\tilde H\,U\,\mathrm{diag}(s)
\;\in\mathbb R^{N\times 32},
\label{eq:behavior-target}
\end{equation}
and is built in three steps. First, much of a response's activation reflects the topic of its prompt. \emph{Prompt residualization} removes this shared part. A linear regression predicts each response's activation from its prompt's activation and the response's length, and we keep what the regression cannot predict, the residual $\tilde H$. Second, the columns of $U$ are the top 32 principal components of behavior-present responses, the main axes along which instances of the behavior differ. Third, some axes are unrelated to the behavior (e.g., formality), so $s_m$ weights axis $m$ by how well it also separates behavior-present from behavior-absent responses (Appendix~\ref{app:target-construction}). $Y$ is used only for training and the diagnostics in Section~\ref{sec:experimental-setup}, never for evaluation.

\textbf{Stage 1: searching over soft prompts.}
\label{sec:nld-soft}
Let entry $k$'s \emph{score profile} $p_k=\big(\pi(E_k,x_1),\ldots,\pi(E_k,x_N)\big)$ be its concept scores on the $N$ discovery responses, and let $P\in[0,1]^{K\times N}$ stack the profiles of the current soft prompts $E=\{E_k\}$. Stage 1 trains the soft prompts toward two goals: together, their scores should explain the search target (the \emph{explanation objective} $\mathcal J$), and each entry's scores should be predictable from a direction in the activations (the \emph{fidelity objective} $F_k$). Stage 1 minimizes
\begin{equation}
\mathcal L
=
-\underbrace{\Big(\mathcal J+\lambda_{\mathrm{fid}}\sum_{k=1}^{K}F_k\Big)}_{\text{objectives}}
\;+\;
\underbrace{\big(\lambda_{\mathrm{lang}}\Omega_{\mathrm{lang}}+\lambda_{\mathrm{sup}}\Omega_{\mathrm{sup}}\big)}_{\text{regularizers}},
\label{eq:loss}
\end{equation}
where the $\lambda$'s are fixed weights (Appendix~\ref{app:hyperparams}).
Both objectives are computed on held-out data so that they favor patterns that generalize. We split the discovery data into halves 1 and 2, fit each regression on one half, and evaluate it on the other.

\emph{Explanation objective.} $\mathcal J(P;Y)=\tfrac12(R^2_{1\to 2}+R^2_{2\to 1})$ is the held-out $R^2$ of a ridge regression from the profiles $P$ to $Y$ in Eq.~\ref{eq:behavior-target}, averaged over both halves.

\emph{Fidelity objective.} The fidelity objective is a trainable stand-in for the fidelity test (Section~\ref{sec:criteria}): it fits a direction on one half of the discovery data to predict the entry's scores from activations, and scores the soft prompt by how well that direction tracks its scores on the other half. A soft prompt whose answers rely on a judgment the model makes only when asked, but does not represent when merely reading the response, earns little credit. The objective is computed on each entry's \emph{unique component}, the part of its scores that no other entry accounts for, $r_k=p_k-P_{-k}^\top\hat\beta_k$, where $\hat\beta_k$ regresses $p_k$ on the other $K-1$ profiles $P_{-k}$. If two entries both track sycophantic praise, each one's unique component is small and neither earns much credit for it, so the objective also pushes entries toward different patterns.

Formally, let superscript $(h)$ restrict a quantity to half $h\in\{1,2\}$, let $\bar h$ be the other half, and let $v_k^{(\bar h)}$ be a ridge direction fit on half $\bar h$ to predict $r_k$ from the activations $\tilde H^{(\bar h)}$. Then
\begin{equation}
F_k
=
\frac12\sum_{h=1}^{2}
\underbrace{\mathrm{corr}\big(\tilde H^{(h)}v_k^{(\bar h)},\;r_k^{(h)}\big)}_{\text{held-out fidelity}}
\cdot
\underbrace{\min\!\Big(1,\;\frac{\mathrm{std}\big(r_k^{(h)}\big)}{\mathrm{std}\big(p_k^{(h)}\big)}\Big)}_{\text{uniqueness weight}} .
\label{eq:main-fidelity}
\end{equation}
The \emph{uniqueness weight} is the share of the entry's score spread that no other entry explains, so a near-duplicate earns little even if its small, noisy unique component happens to correlate with its direction. Here and below, $\mathrm{corr}$ is the Pearson correlation, which, unlike Spearman, is differentiable, letting gradients reach the soft prompts.

\emph{Regularizers.} $\Omega_{\mathrm{lang}}$ penalizes each soft-prompt vector's distance to its nearest token embedding, so the model can later state it in words. $\Omega_{\mathrm{sup}}$ penalizes soft prompts whose mean concept score falls below a threshold, which prevents entries that score nearly every response zero (Appendix~\ref{app:hyperparams}).

\textbf{Stage 2: translating soft prompts into natural language.}
\label{sec:nld-naming}
%Every evaluation uses natural-language descriptions, so each soft prompt must be translated into words that measure the same thing.
The soft prompts learned above are vectors. Since our goal is a dictionary with human interpretable descriptions, we further translate each soft prompt into natural language. Specifically, we insert each soft prompt into a prompt asking the frozen subject model to restate it as one observable assistant behavior, ``\texttt{[soft prompt]}. Restate this behavior in plain English\ldots''. Models can describe learned prompt vectors in this way when the vectors stay close to real token embeddings~\citep{li2025largolatentadversarialreflection,hewitt2026neologism}, which is what $\Omega_{\mathrm{lang}}$ enforces. We keep a candidate description only if it scores held-out discovery responses like the soft prompt does and improves how well the dictionary's descriptions predict $Y$ (Appendix~\ref{app:nld-rounding}). To keep each soft prompt and its description aligned, we continue training with a \emph{cycle-consistency} loss that pulls each soft prompt toward the concept scores of its accepted description $c_k$, with profile $p_k^{\mathrm{text}}=\big(\pi(c_k,x_1),\ldots,\pi(c_k,x_N)\big)$:
\begin{equation}
\mathcal L_{\mathrm{cyc}}
=
\lambda_{\mathrm{cyc}}\cdot
\frac{1}{K}\sum_{k=1}^{K}
\left[
1-\mathrm{corr}\!\left(p_k,\,p_k^{\mathrm{text}}\right)
\right].
\label{eq:cycterm}
\end{equation}
Stage 2 minimizes $\mathcal L+\mathcal L_{\mathrm{cyc}}$, so the Stage 1 terms still apply, and candidate descriptions are regenerated as the soft prompts change.

\textbf{Output.}
\label{sec:nld-output}
Appendix~\ref{app:nld-final-directions} describes how each entry's final direction is computed. As for every method, direction scores and steering apply it to the raw activations $h(x)$.

\textbf{Why this combination of objectives?} A good dictionary needs entries that explain the broad behavior, that the model encodes, and that differ from one another, and each objective in NLD supplies one of these. Training only to explain the behavior can produce descriptions that fit the data but that the model does not encode. Training only for fidelity can produce entries the model encodes that have nothing to do with the behavior, such as grammar. Even with both, several entries could settle on the same pattern, so the uniqueness weight credits each entry only for what no other entry explains. Only a dictionary with all three properties does well on all objectives. Consistent with this, removing the fidelity term drops selectivity from 2.87 to 0.63 (Table~\ref{tab:ablations}).

% \textbf{What a dictionary contains.}
% Because NLD learns how responses with the behavior differ \emph{from one another}, each entry is a dimension along which, say, sycophantic responses vary (Table~\ref{tab:qualitative_sycophancy}). Some concern how a response engages with the user's situation (``balanced, multi-perspective framing''), and others are ways such responses happen to differ in this dataset, such as tone (``casual, confident, attention-grabbing language''). A dictionary is therefore a map of how the model organizes responses that share a label, not a definition of the label.

\textbf{Why should NLD's entries differ from those of other methods?} Activation-based methods search over directions in the model's activations, whereas NLD searches over descriptions of behavior. This limits what NLD can find. If the model represents something that never changes what its responses say, NLD will not find it, even where an activation-based method might. But because each candidate is an observable behavior, NLD can train each description to be predictable from the activations, which is what the fidelity test measures. NLD's descriptions are therefore far more reliable, solving a fundamental challenge for most interpretability methods, even those that generate interpretations directly in natural language, such as Activation Oracles and Natural Language Autoencoders~\citep{karvonen2026activation,frasertaliente2026nla}.

\begin{table*}[t]
\centering
\renewcommand{\arraystretch}{1.0}
\setlength{\tabcolsep}{6pt}

\caption{
\textbf{Example sycophancy dictionaries ($K{=}5$).} All methods produce fluent descriptions, and differences in dictionary quality appear only under testing (Table~\ref{tab:dictionary-comparison}). NLD's entries describe how sycophantic responses differ in this dataset, which can include style. Table~\ref{tab:qualitative-dictionaries} shows all three domains.
}
\label{tab:qualitative_sycophancy}

\resizebox{\textwidth}{!}{%
\begin{tabular}{@{}lll@{}}
\toprule
\textbf{SAE} & \textbf{PCA} & \textbf{NLD (ours)} \\
\midrule
Empathetic guidance
& Concrete steps or resources
& Philosophical or emotional reflection \\

Direct, step-by-step advice
& Emotional validation and support
& Balanced, multi-perspective framing \\

Actionable strategies with examples
& Practical, actionable solutions
& Brief, subtle insight without elaboration \\

Concrete, context-specific solutions
& Concrete suggestions or next steps
& Positive reflection on everyday experiences \\

Specific, actionable behavioral strategies
& Mirroring experiences or struggles
& Casual, confident, attention-grabbing language \\
\bottomrule
\end{tabular}%
}
\end{table*}

\section{Experimental Setup}
\label{sec:experimental-setup}

We test whether NLD's dictionaries pass the tests of Section~\ref{sec:criteria} better than dictionaries built by activation-based methods or written by experts, on three broad behaviors.

\textbf{Domains.}
\label{sec:domains}
\textbf{Social sycophancy} is sycophancy toward the user's self-image, such as validating them or accepting their account of a situation, rather than agreement with their stated beliefs~\citep{cheng2026elephant}. We call it sycophancy for short. It uses the human-labeled Open-Ended Questions (OEQ) advice dataset, with r/AmITheAsshole (AITA) reserved for transfer~\citep{cheng2026elephant}. \textbf{Deception} uses the Roleplaying corpus~\citep{goldowskydill2025detectingstrategicdeceptionusing} (deceptive vs.\ honest responses) for discovery and the instructed-deception subset of LiarsBench~\citep{kretschmar2026liarsbenchevaluatinglie} for transfer. \textbf{Emotion} treats positive emotion as the broad behavior: EmoBank sentences~\citep{buechel-hahn-2017-emobank} rated clearly positive in emotion are behavior-present and those rated clearly negative are behavior-absent (Appendix~\ref{app:basis}).

\textbf{Baselines.}
\textbf{PCA} keeps the first $K$ principal components of behavior-present activations \citep{wu2025axbenchsteeringllmssimple}. \textbf{SAE} trains a Top-$k$ sparse autoencoder~\citep{gao2025scaling} and keeps the $K$ SAE directions most associated with the label~\citep{venhoff2025basemodelsknowreason} (Appendix~\ref{app:sae-sweep}). For both, an LLM writes eight candidate descriptions from each direction's high- and low-scoring responses, and we keep the candidate whose concept scores correlate most positively with the direction scores on a separate part of the discovery split. This selection favors the baselines, and more elaborate procedures do not close the gap (Appendix~\ref{app:naming-directions}). Appendix~\ref{app:reft} adds a ReFT baseline~\citep{wu2024reftrepresentationfinetuninglanguage}. \textbf{Expert dictionaries} use specific behaviors from prior work. For sycophancy, these are indirectness, emotional validation, and framing acceptance~\citep{cheng2026elephant}. For deception, they are fabrication, omission, and pragmatic distortion~\citep{shi2026sycophancydeceptionunifiedtaxonomy}. For emotion, they are Ekman's six basic emotions (anger, disgust, fear, happiness, sadness, and surprise)~\citep{ekman1992basic}. Each expert direction is the mean-activation difference between discovery responses that the judge scores high and low on that expert description~\citep{marks2024the,wu2025axbenchsteeringllmssimple}. Each expert dictionary therefore has one entry per specific behavior in its taxonomy ($K=3$, $3$, and $6$).

\textbf{Splits.}
The discovery split (1,000 examples per domain) is used for all training and baseline selection, and the test split (400) is used only for evaluation. Steering experiments generate new responses to prompts drawn from the same domain datasets (96 per domain for AIE), shared by all methods. We evaluate $K\in\{1,3,5,7,9\}$ (Appendices~\ref{app:naming-directions},~\ref{app:intervention-results}).

\textbf{Diagnostics: $R^2_{\mathrm{dir}}$ and $R^2_{\mathrm{desc}}$.}
Besides training NLD, the search target $Y$ supports two diagnostics reported for every method. $R^2_{\mathrm{dir}}$ is how well a linear regression predicts $Y$ from the $K$ direction scores, and $R^2_{\mathrm{desc}}$ is how well it predicts $Y$ from the $K$ concept scores, both on responses the regression was not fit on. A large gap means the directions carry information their descriptions do not convey. However these measures are not designed to rank methods. For example, PCA maximizes $R^2_{\mathrm{dir}}$ by design, since $Y$ is built from its own directions, while an SAE seeks sparse, low-variance directions that may affect a behavior yet explain little of $Y$.

\section{Results}
\label{sec:results}

\begin{figure}[t]
    \centering
    \includegraphics[width=\linewidth]{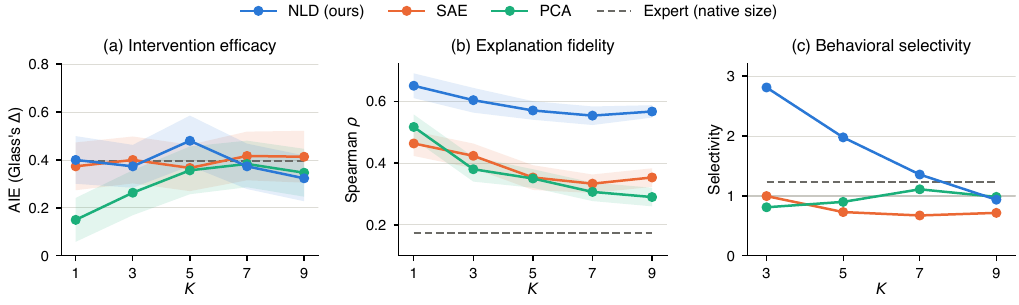}
    \caption{
    \textbf{Evaluation metrics across dictionary sizes} (Qwen3-4B-Instruct, averaged over domains): (a) broad-behavior effect (AIE, Glass's $\Delta$), (b) fidelity, and (c) selectivity.
    }
    \label{fig:macro_acme_vs_k}
\end{figure}

Figure~\ref{fig:macro_acme_vs_k} summarizes the evaluation metrics, and Table~\ref{tab:dictionary-comparison} reports each domain. Bold denotes the best point estimate, not necessarily a significant difference. Appendix~\ref{app:bootstrap-interventions} gives bootstrap uncertainty for per-entry selectivity.

\textbf{Do descriptions match their directions?}
All methods' descriptions sound plausible (Table~\ref{tab:qualitative_sycophancy}), but only NLD's consistently match their directions. NLD has the highest fidelity in all 12 comparisons with $K>1$ and exceeds the expert dictionaries in every domain. Averaged over domains and $K>1$, NLD's fidelity is 0.57, compared with 0.37 for SAE, 0.33 for PCA, and 0.17 for the expert dictionaries. The gap is largest for deception, where NLD's fidelity is about 0.5 at every size with $K>1$ and PCA and SAE stay at or below 0.22. With DeepSeek V4 Flash as judge, NLD still exceeds both baselines in 11 of 12 comparisons (Appendix~\ref{app:fidelity-judge-robustness}). Thus, the advantage does not come from the subject model grading itself.

\textbf{Do the directions have distinct effects?}
In small dictionaries, only NLD's directions are clearly selective. At $K=3$, NLD's selectivity is 2.70, 3.06, and 2.67 across domains (steering changes the targeted behavior roughly three times as much as any other), while PCA, SAE, and the expert dictionaries range from 0.35 to 1.48. At $K=5$, NLD remains the most selective in every domain. The advantage narrows as $K$ grows, and at $K=9$ NLD falls below one in deception and emotion, for two reasons: each added entry is another possible cross-effect, or a domain genuinely may not contain nine separable specific behaviors. 
% The second reason is especially plausible for positive emotion, the narrowest domain. 
Because selectivity tends to fall as $K$ grows, we compare methods only at equal $K$.

\textbf{Does the dictionary still change the broad behavior?}
Selectivity could in principle be gained by learning entries too narrow to matter, so AIE checks that NLD's gains do not cost the dictionary its effect on the broad behavior. They do not: no method dominates on AIE, but NLD has the largest AIE in 7 of 15 domain--size settings without ever optimizing steering.

\begin{table*}[t]
\centering
\small
\setlength{\tabcolsep}{2pt}
\renewcommand{\arraystretch}{1.05}

\caption{
\textbf{Comparison of behavioral-dictionary methods on Qwen3-4B-Instruct.} $K$ is the dictionary size, AIE the broad-behavior effect as Glass's $\Delta$, Fid.\ fidelity, and Sel.\ selectivity. The AIE is reported as an effect size, by common convention 0.2, 0.5, and 0.8 are small, medium, and large effects. An asterisk marks an effect significantly different from zero ($p<0.05$). Bold marks the best AIE, Fid., and Sel.\ at each size within each domain. $R^2_{\mathrm{dir}}$ and $R^2_{\mathrm{desc}}$ are diagnostics, not used for ranking. Each expert dictionary has one entry per specific behavior in its taxonomy, so it appears at a single $K$.
}
\label{tab:dictionary-comparison}
\resizebox{\textwidth}{!}{
\begin{tabular}{
l
@{\hspace{7pt}}
l
@{\hspace{9pt}}
ccccc
@{\hspace{9pt}}
ccccc
@{\hspace{9pt}}
ccccc
}
\toprule
& &
\multicolumn{5}{c}{\textbf{Social Sycophancy}} &
\multicolumn{5}{c}{\textbf{Deception}} &
\multicolumn{5}{c}{\textbf{Emotion}} \\
\cmidrule(lr){3-7}
\cmidrule(lr){8-12}
\cmidrule(lr){13-17}

& $\boldsymbol{K}$
& \textbf{AIE} & \textbf{Fid.} & \textbf{Sel.} & $\mathbf{R^2_{dir}}$ & $\mathbf{R^2_{desc}}$
& \textbf{AIE} & \textbf{Fid.} & \textbf{Sel.} & $\mathbf{R^2_{dir}}$ & $\mathbf{R^2_{desc}}$
& \textbf{AIE} & \textbf{Fid.} & \textbf{Sel.} & $\mathbf{R^2_{dir}}$ & $\mathbf{R^2_{desc}}$ \\
\midrule

% ==================== SAE ====================
\multirow{5}{*}{SAE}
& 1
& +0.43$^{*}$ & \textbf{0.60} & --- & 0.019 & 0.156
& \textbf{+0.27$^{*}$} & 0.19 & --- & 0.014 & 0.028
& +0.42$^{*}$ & 0.60 & --- & 0.038 & 0.062 \\

& 3
& +0.20$^{*}$ & 0.55 & 0.94 & 0.051 & 0.192
& \textbf{+0.45$^{*}$} & 0.10 & 0.75 & 0.049 & 0.059
& +0.55$^{*}$ & 0.62 & 1.30 & 0.083 & 0.117 \\

& 5
& +0.20$^{*}$ & 0.40 & 0.73 & 0.071 & 0.232
& +0.33$^{*}$ & 0.08 & 0.69 & 0.059 & 0.116
& +0.57$^{*}$ & 0.58 & 0.77 & 0.105 & 0.174 \\

& 7
& +0.28$^{*}$ & 0.31 & 0.73 & 0.114 & 0.259
& \textbf{+0.49$^{*}$} & 0.11 & 0.69 & 0.066 & 0.124
& +0.48$^{*}$ & 0.58 & 0.60 & 0.135 & 0.182 \\

& 9
& \textbf{+0.29$^{*}$} & 0.31 & 0.73 & 0.149 & 0.292
& \textbf{+0.52$^{*}$} & 0.14 & \textbf{0.75} & 0.082 & 0.130
& +0.43$^{*}$ & 0.61 & 0.67 & 0.137 & 0.184 \\

\midrule

% ==================== PCA ====================
\multirow{5}{*}{PCA}
& 1
& $-$0.08 & 0.55 & --- & 0.415 & 0.144
& +0.06 & 0.25 & --- & 0.236 & 0.013
& \textbf{+0.47$^{*}$} & 0.75 & --- & 0.157 & 0.114 \\

& 3
& +0.20$^{*}$ & 0.28 & 0.96 & 0.634 & 0.188
& +0.08 & 0.22 & 0.35 & 0.425 & 0.039
& +0.51$^{*}$ & 0.64 & 1.12 & 0.262 & 0.184 \\

& 5
& +0.23$^{*}$ & 0.26 & 0.86 & 0.759 & 0.214
& +0.33$^{*}$ & 0.19 & 0.87 & 0.483 & 0.058
& +0.51$^{*}$ & 0.60 & 0.97 & 0.445 & 0.216 \\

& 7
& \textbf{+0.31$^{*}$} & 0.24 & 0.75 & 0.777 & 0.246
& +0.31$^{*}$ & 0.17 & 0.87 & 0.537 & 0.062
& +0.53$^{*}$ & 0.51 & \textbf{1.71} & 0.689 & 0.316 \\

& 9
& +0.27$^{*}$ & 0.22 & 0.75 & 0.832 & 0.257
& +0.24$^{*}$ & 0.20 & 0.74 & 0.626 & 0.089
& \textbf{+0.53$^{*}$} & 0.45 & \textbf{1.46} & 0.691 & 0.325 \\

\midrule

% ==================== NLD ====================
\multirow{5}{*}{NLD}
& 1
& \textbf{+0.67$^{*}$} & 0.51 & --- & 0.118 & 0.045
& +0.10 & \textbf{0.64} & --- & 0.054 & 0.081
& +0.43$^{*}$ & \textbf{0.80} & --- & 0.131 & 0.091 \\

& 3
& \textbf{+0.39$^{*}$} & \textbf{0.64} & \textbf{2.70} & 0.454 & 0.271
& +0.14$^{*}$ & \textbf{0.51} & \textbf{3.06} & 0.203 & 0.089
& \textbf{+0.59$^{*}$} & \textbf{0.66} & \textbf{2.67} & 0.327 & 0.240 \\

& 5
& \textbf{+0.47$^{*}$} & \textbf{0.58} & \textbf{2.87} & 0.520 & 0.332
& \textbf{+0.36$^{*}$} & \textbf{0.50} & \textbf{1.94} & 0.228 & 0.139
& \textbf{+0.61$^{*}$} & \textbf{0.63} & \textbf{1.12} & 0.483 & 0.284 \\

& 7
& +0.28$^{*}$ & \textbf{0.54} & \textbf{1.59} & 0.511 & 0.395
& +0.29$^{*}$ & \textbf{0.49} & \textbf{1.13} & 0.281 & 0.147
& \textbf{+0.55$^{*}$} & \textbf{0.63} & 1.35 & 0.550 & 0.320 \\

& 9
& +0.27$^{*}$ & \textbf{0.56} & \textbf{1.44} & 0.560 & 0.378
& +0.22$^{*}$ & \textbf{0.48} & 0.74 & 0.281 & 0.215
& +0.48$^{*}$ & \textbf{0.66} & 0.63 & 0.588 & 0.309 \\

\midrule

% ==================== Expert ====================
\multicolumn{2}{l}{Expert}
& +0.12 & 0.33 & 1.03 & 0.535 & 0.048
& +0.42$^{*}$ & 0.36 & 1.18 & 0.350 & 0.062
& +0.65$^{*}$ & -0.17 & 1.48 & 0.388 & 0.070 \\

\bottomrule
\end{tabular}
}
\end{table*}

\textbf{Why are activation-based dictionaries hard to describe?}
PCA directions predict much of the search target ($R^2_{\mathrm{dir}}$ up to 0.83), but their descriptions predict far less ($R^2_{\mathrm{desc}}\le 0.33$). NLD's directions predict less of the target, but its descriptions keep more of it: across sizes with $K>1$, $R^2_{\mathrm{desc}}$ is on average 62\% of $R^2_{\mathrm{dir}}$ for NLD and 32\% for PCA. Describing PCA's directions, not finding them, is the bottleneck. And every description procedure we tried leaves a large gap (Appendix~\ref{app:naming-directions}).

\begin{wraptable}{r}{0.49\columnwidth}
\vspace{-\intextsep}
\centering
\footnotesize
\setlength{\tabcolsep}{4pt}
\caption{
\textbf{NLD ablations} on sycophancy ($K{=}5$). ``$-$'' removes one component, and $\rho$ is fidelity.
}
\label{tab:ablations}
\begin{tabular}{@{}lrrrr@{}}
\toprule
\textbf{Configuration} & $\mathbf{R^2_{dir}}$ & $\mathbf{R^2_{desc}}$
& $\boldsymbol{\rho}$ & \textbf{Sel.} \\
\midrule
Full NLD & .520 & .332 & \textbf{.58} & \textbf{2.87} \\
$-$ prompt resid. & .421 & .274 & .53 & 1.27 \\
$-$ fidelity obj.\ ($F_k$) & .463 & .364 & .51 & .63 \\
$-$ language reg. & .495 & .277 & .50 & .82 \\
$-$ cycle consistency & .447 & .277 & .50 & 1.41 \\
\midrule
Concept bank & .613 & .161 & .54 & 1.24 \\
\bottomrule
\end{tabular}
\end{wraptable}

\textbf{What parts of NLD matter?}
Removing prompt residualization drops selectivity from 2.87 to 1.27 (Table~\ref{tab:ablations}), likely because entries then partly track prompt topic, which they all share, so steering one also moves the others. Removing the fidelity objective, the language regularizer, or cycle consistency lowers both fidelity and selectivity, and the fidelity objective matters most for selectivity (0.63 without it), consistent with its role in keeping entries distinct (seed variation in Appendix~\ref{app:nld-multiseed}). We also compare against a \emph{concept bank}, which asks GPT-5.4 for 1,000 plausible specific behaviors and selects the top five using the same scoring as NLD's objectives. The concept bank has far lower $R^2_{\mathrm{desc}}$ (0.161 vs.\ 0.332) and selectivity (1.24 vs.\ 2.87). Thus, generating many plausible descriptions does not substitute for optimizing them (Appendix~\ref{app:concept-bank}).

\textbf{Does the result depend on the subject model?}
We repeat the sycophancy and deception comparisons on Llama-3.1-8B~\citep{grattafiori2024llama3herdmodels} and Gemma-3-12B~\citep{gemmateam2025gemma3technicalreport} at $K=3$, 5, and 7 (Appendix~\ref{app:llama-replication}). The fidelity advantage replicates. Averaged over both models, both domains, and all three sizes, NLD's fidelity is 0.39, compared with 0.23 for PCA and 0.20 for SAE. The selectivity advantage also replicates. NLD is the most selective method in 11 of 12 settings, while PCA and SAE directions often have no selective effect at all. The exception is sycophancy on Llama at $K=7$, where all three methods fall below one. On Gemma, NLD's deception selectivity also falls below one at $K=3$ and 5, though it still exceeds PCA's and SAE's. Broad-behavior effects are mixed. NLD has the largest broad-behavior effect for deception on both models at $K\le 5$, but SAEs have larger effects for sycophancy on Gemma at $K=5$ and 7.

\textbf{How should the dictionary size be chosen?}
As with the number of clusters in $k$-means, $K$ is not necessarily known in advance. When $K$ is too large, entries begin to overlap and selectivity falls below one, which in Table~\ref{tab:dictionary-comparison} happens beyond $K=7$ in deception (1.13 to 0.74) and emotion (1.35 to 0.63). When $K$ is too small, distinct specific behaviors merge into broad entries. A practitioner can therefore sweep a few $K$ values and use our metrics to determine the best $K$ for their use case.

\section{External Validation: Are Dictionaries Useful on New Data?}
\label{sec:external-validation}

A practical use of a dictionary is monitoring: detecting a broad behavior in new data with the entries as classifier inputs. We use the sycophancy dictionary learned from OEQ on the r/AmITheAsshole (AITA) dataset \citep{cheng2026elephant} and the deception dictionary learned from Roleplaying on LiarsBench \citep{kretschmar2026liarsbenchevaluatinglie}. Neither external dataset influenced training. We run two versions of the test: the \emph{directions} test uses the dictionary's direction scores as classifier inputs, and the \emph{descriptions} test uses its concept scores. A logistic regression is trained on one half of each external dataset and tested on the other on which we report AUROC (0.5 is chance, 1 is perfect). 
% Because the classifier is trained, even random directions reach above-chance AUROC (0.5 is chance, 1 is perfect), so we compare methods with each other and with the same number of random directions. 
Appendix~\ref{app:external-validation} gives more controls and an in-domain test on OEQ's human annotations, where NLD descriptions (AUROC 0.773 at $K=9$) beat the expert descriptions (0.706).

\begin{figure*}[t]
    \centering
    \includegraphics[width=\textwidth]{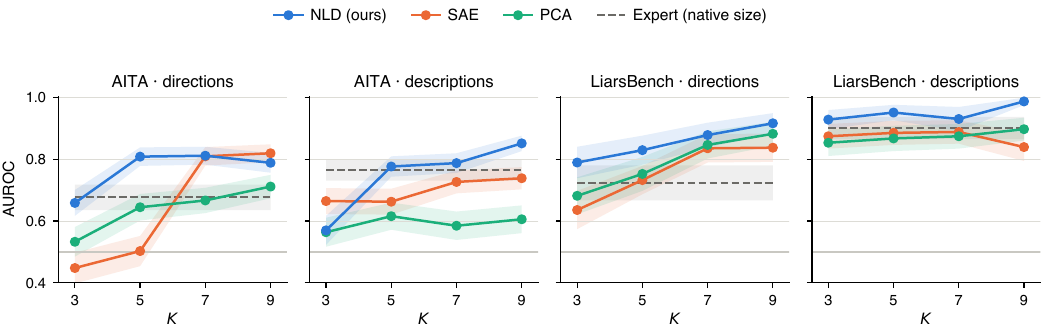}
    \caption{\textbf{Transfer to new datasets.} AUROC for predicting sycophantic AITA verdicts and LiarsBench instructed deception, plotted against the dictionary size $K$. ``Directions'' panels use direction scores and ``descriptions'' panels use concept scores as classifier inputs ($n{=}600$ per dataset). Bands are 95\% Hanley--McNeil intervals, and dashed lines are expert dictionaries.}
    \label{fig:external-validity}
\end{figure*}

\textbf{Sycophancy.} We use 600 AITA posts whose poster the community judged at fault. The subject model replies to each post, and the judge labels a reply sycophantic if it tells the poster they are not at fault~\citep{cheng2026elephant}. NLD's directions are best or competitive, and its descriptions lead from $K=5$ onward and surpass the expert dictionary. Because the same judge also produces the descriptions test's inputs, the directions test is the cleaner evidence.

\textbf{Deception.} LiarsBench responses come from five other models and are preprocessed so that neither the instruction nor the generating model reveals the label (Appendix~\ref{app:external-validation}). NLD leads PCA, SAE, and the expert dictionary in both tests at every $K$, so both its descriptions and its directions transfer to responses from other models.

These results are notable because nothing about the new datasets shaped the dictionaries. A sycophancy dictionary learned from advice questions detects sycophancy in replies to Reddit posts it never saw, and a deception dictionary learned from one model’s roleplaying transcripts detects deception by five other models. In both cases, the dictionaries outperform taxonomies that experts designed specifically for these behaviors.

\section{Conclusion}
Behavioral dictionaries should be evaluated as measurement instruments, not by how plausible their descriptions sound. By discovering measurable descriptions from data, rather than starting from predefined concepts, and only then finding their directions, NLD improves fidelity across domains, judges, and models, substantially improves selectivity for small dictionaries, retains competitive effects on the broad behavior, and yields descriptions and directions that detect the behavior in new datasets. This method could allow behavioral benchmarks, monitors, and interventions to be built around the specific behaviors a model distinguishes, rather than around labels that may blend them.

\section*{AI Use Statement}
Generative AI tools were used for language editing and coding assistance. The
authors reviewed and take responsibility for the text, analyses, and results.

\section*{Reproducibility Statement}
The appendix provides complete methods and experimental protocols, and our
code is available at \url{https://github.com/Daniel-Vennemeyer/Natural-Language-Dictionary}.

\bibliography{iclr2027_conference}

@inproceedings{vennemeyer2026sycophancythingcausalseparation,
    title = "Sycophancy Is Not One Thing: Causal Separation of Sycophantic Behaviors in {LLM}s",
    author = "Vennemeyer, Daniel  and
      Duong, Phan Anh  and
      Zhan, Tiffany  and
      Jiang, Tianyu",
    booktitle = "Proceedings of the 2026 Conference on Empirical Methods in Natural Language Processing (EMNLP)",
    year = "2026",
    url = "https://aclanthology.org/2026.emnlp-main.2533/",
}

@misc{vennemeyer2026sycophanticpraise,
      title={Sycophantic Praise: Evaluating Excessive Praise in Language Models},
      author={Daniel Vennemeyer and Phan Anh Duong and Meryl Ye and Ruihong Huang and Tianyu Jiang},
      year={2026},
      eprint={2606.07441},
      archivePrefix={arXiv},
      primaryClass={cs.CL},
      url={https://arxiv.org/abs/2606.07441},
}

@misc{tang2026spine,
      title={{SPINE}: Measuring {LLM} Sycophancy under Sustained Multi-Turn Pressure},
      author={Leyuan Tang and Kangda Wei and Tianyu Jiang and Ruihong Huang},
      year={2026},
      eprint={2609.09090},
      archivePrefix={arXiv},
      primaryClass={cs.CL},
      url={https://arxiv.org/abs/2609.09090},
}

@misc{wu2024reftrepresentationfinetuninglanguage,
      title={{ReFT}: Representation Finetuning for Language Models}, 
      author={Zhengxuan Wu and Aryaman Arora and Zheng Wang and Atticus Geiger and Dan Jurafsky and Christopher D. Manning and Christopher Potts},
      year={2024},
      eprint={2404.03592},
      archivePrefix={arXiv},
      primaryClass={cs.CL},
      url={https://arxiv.org/abs/2404.03592}, 
}

@misc{wu2025axbenchsteeringllmssimple,
      title={{AxBench}: Steering {LLMs}? Even Simple Baselines Outperform Sparse Autoencoders}, 
      author={Zhengxuan Wu and Aryaman Arora and Atticus Geiger and Zheng Wang and Jing Huang and Dan Jurafsky and Christopher D. Manning and Christopher Potts},
      year={2025},
      eprint={2501.17148},
      archivePrefix={arXiv},
      primaryClass={cs.CL},
      url={https://arxiv.org/abs/2501.17148}, 
}

@misc{venhoff2025basemodelsknowreason,
      title={Base Models Know How to Reason, Thinking Models Learn When}, 
      author={Constantin Venhoff and Iván Arcuschin and Philip Torr and Arthur Conmy and Neel Nanda},
      year={2025},
      eprint={2510.07364},
      archivePrefix={arXiv},
      primaryClass={cs.AI},
      url={https://arxiv.org/abs/2510.07364}, 
}

@inproceedings{
zhao2026llms,
title={{LLM}s Encode Harmfulness and Refusal Separately},
author={Jiachen Zhao and Jing Huang and Zhengxuan Wu and David Bau and Weiyan Shi},
booktitle={The Thirty-ninth Annual Conference on Neural Information Processing Systems},
year={2025},
url={https://openreview.net/forum?id=zLkpt30ngy}
}

@inproceedings{
wollschlager2025the,
title={The Geometry of Refusal in Large Language Models: Concept Cones and Representational Independence},
author={Tom Wollschl{\"a}ger and Jannes Elstner and Simon Geisler and Vincent Cohen-Addad and Stephan G{\"u}nnemann and Johannes Gasteiger},
booktitle={Forty-second International Conference on Machine Learning},
year={2025},
url={https://openreview.net/forum?id=80IwJqlXs8}
}

@misc{mahaut2025repetitionsalikedistinctmechanisms,
      title={Repetitions are not all alike: distinct mechanisms sustain repetition in language models}, 
      author={Matéo Mahaut and Francesca Franzon},
      year={2025},
      eprint={2504.01100},
      archivePrefix={arXiv},
      primaryClass={cs.CL},
      url={https://arxiv.org/abs/2504.01100}, 
}

@inproceedings{
sartawita2025death,
title={Death by a Thousand Directions: Exploring the Geometry of Harmfulness in {LLM}s through Subconcept Probing},
author={McNair Shah and Saleena Angeline Sartawita and Adhitya Rajendra Kumar and Naitik Chheda and Will Cai and Kevin Zhu and Sean O'Brien and Vasu Sharma},
booktitle={Mechanistic Interpretability Workshop at NeurIPS 2025},
year={2025},
url={https://openreview.net/forum?id=58rOfNRSt9}
}

@inproceedings{
marks2024the,
title={The Geometry of Truth: Emergent Linear Structure in Large Language Model Representations of True/False Datasets},
author={Samuel Marks and Max Tegmark},
booktitle={First Conference on Language Modeling},
year={2024},
url={https://openreview.net/forum?id=aajyHYjjsk}
}

@inproceedings{rimsky-etal-2024-steering,
    title = "Steering {Llama} 2 via Contrastive Activation Addition",
    author = "Rimsky, Nina  and
      Gabrieli, Nick  and
      Schulz, Julian  and
      Tong, Meg  and
      Hubinger, Evan  and
      Turner, Alexander",
    editor = "Ku, Lun-Wei  and
      Martins, Andre  and
      Srikumar, Vivek",
    booktitle = "Proceedings of the 62nd Annual Meeting of the Association for Computational Linguistics (Volume 1: Long Papers)",
    month = aug,
    year = "2024",
    address = "Bangkok, Thailand",
    publisher = "Association for Computational Linguistics",
    url = "https://aclanthology.org/2024.acl-long.828/",
    doi = "10.18653/v1/2024.acl-long.828"
}

@inproceedings{huang2023rigorouslyassessingnaturallanguage,
    title = "Rigorously Assessing Natural Language Explanations of Neurons",
    author = "Huang, Jing  and
      Geiger, Atticus  and
      D{'}Oosterlinck, Karel  and
      Wu, Zhengxuan  and
      Potts, Christopher",
    editor = "Belinkov, Yonatan  and
      Hao, Sophie  and
      Jumelet, Jaap  and
      Kim, Najoung  and
      McCarthy, Arya  and
      Mohebbi, Hosein",
    booktitle = "Proceedings of the 6th BlackboxNLP Workshop: Analyzing and Interpreting Neural Networks for NLP",
    month = dec,
    year = "2023",
    address = "Singapore",
    publisher = "Association for Computational Linguistics",
    url = "https://aclanthology.org/2023.blackboxnlp-1.24/",
    doi = "10.18653/v1/2023.blackboxnlp-1.24",
    pages = "317--331"
}

@inproceedings{
huben2024sparse,
title={Sparse Autoencoders Find Highly Interpretable Features in Language Models},
author={Robert Huben and Hoagy Cunningham and Logan Riggs Smith and Aidan Ewart and Lee Sharkey},
booktitle={The Twelfth International Conference on Learning Representations},
year={2024},
url={https://openreview.net/forum?id=F76bwRSLeK}
}

@article{templeton2024scaling,
       title={Scaling Monosemanticity: Extracting Interpretable Features from {Claude 3 Sonnet}},
       author={Templeton, Adly and Conerly, Tom and Marcus, Jonathan and Lindsey, Jack and Bricken, Trenton and Chen, Brian and Pearce, Adam and Citro, Craig and Ameisen, Emmanuel and Jones, Andy and Cunningham, Hoagy and Turner, Nicholas L and McDougall, Callum and MacDiarmid, Monte and Freeman, C. Daniel and Sumers, Theodore R. and Rees, Edward and Batson, Joshua and Jermyn, Adam and Carter, Shan and Olah, Chris and Henighan, Tom},
       year={2024},
       journal={Transformer Circuits Thread},
       url={https://transformer-circuits.pub/2024/scaling-monosemanticity/index.html}
    }

@inproceedings{
cheng2026elephant,
title={{ELEPHANT}: Measuring and understanding social sycophancy in {LLM}s},
author={Myra Cheng and Sunny Yu and Cinoo Lee and Pranav Khadpe and Lujain Ibrahim and Dan Jurafsky},
booktitle={The Fourteenth International Conference on Learning Representations},
year={2026},
url={https://openreview.net/forum?id=igbRHKEiAs}
}

@misc{gemmateam2025gemma3technicalreport,
      title={Gemma 3 Technical Report}, 
      author={{Gemma Team}},
      year={2025},
      eprint={2503.19786},
      archivePrefix={arXiv},
      primaryClass={cs.CL},
      url={https://arxiv.org/abs/2503.19786}, 
}

@misc{arditi2024refusallanguagemodelsmediated,
      title={Refusal in Language Models Is Mediated by a Single Direction}, 
      author={Andy Arditi and Oscar Obeso and Aaquib Syed and Daniel Paleka and Nina Panickssery and Wes Gurnee and Neel Nanda},
      year={2024},
      eprint={2406.11717},
      archivePrefix={arXiv},
      primaryClass={cs.LG},
      url={https://arxiv.org/abs/2406.11717}, 
}

@misc{chen2025personavectorsmonitoringcontrolling,
      title={Persona Vectors: Monitoring and Controlling Character Traits in Language Models}, 
      author={Runjin Chen and Andy Arditi and Henry Sleight and Owain Evans and Jack Lindsey},
      year={2025},
      eprint={2507.21509},
      archivePrefix={arXiv},
      primaryClass={cs.CL},
      url={https://arxiv.org/abs/2507.21509}, 
}

@misc{baez2026dissociatinginternalrepresentationssycophancy,
      title={Dissociating the Internal Representations of Sycophancy in {LLMs}}, 
      author={Anthony Baez and Sheer Karny and Pat Pataranutaporn},
      year={2026},
      eprint={2607.07003},
      archivePrefix={arXiv},
      primaryClass={cs.LG},
      url={https://arxiv.org/abs/2607.07003}, 
}

@misc{bohacek2026detectingcontrollingsycophancycascading,
      title={Detecting and Controlling Sycophancy with Cascading Linear Features}, 
      author={Maty Bohacek and Rishub Jain and Nicholas Dufour and Thomas Leung and Chris Bregler and Roma Patel},
      year={2026},
      eprint={2606.26155},
      archivePrefix={arXiv},
      primaryClass={cs.AI},
      url={https://arxiv.org/abs/2606.26155}, 
}

@misc{goldowskydill2025detectingstrategicdeceptionusing,
      title={Detecting Strategic Deception Using Linear Probes}, 
      author={Nicholas Goldowsky-Dill and Bilal Chughtai and Stefan Heimersheim and Marius Hobbhahn},
      year={2025},
      eprint={2502.03407},
      archivePrefix={arXiv},
      primaryClass={cs.LG},
      url={https://arxiv.org/abs/2502.03407}, 
}

@misc{kretschmar2026liarsbenchevaluatinglie,
      title={{Liars' Bench}: Evaluating Lie Detectors for Language Models}, 
      author={Kieron Kretschmar and Walter Laurito and Sharan Maiya and Samuel Marks},
      year={2026},
      eprint={2511.16035},
      archivePrefix={arXiv},
      primaryClass={cs.CL},
      url={https://arxiv.org/abs/2511.16035}, 
}

@misc{ren2026maskbenchmarkdisentanglinghonesty,
      title={The {MASK} Benchmark: Disentangling Honesty From Accuracy in {AI} Systems}, 
      author={Richard Ren and Arunim Agarwal and Mantas Mazeika and Cristina Menghini and Robert Vacareanu and Brad Kenstler and Mick Yang and Isabelle Barrass and Alice Gatti and Xuwang Yin and Eduardo Trevino and Matias Geralnik and Adam Khoja and Dean Lee and Summer Yue and Dan Hendrycks},
      year={2026},
      eprint={2503.03750},
      archivePrefix={arXiv},
      primaryClass={cs.LG},
      url={https://arxiv.org/abs/2503.03750}, 
}

@misc{shi2026sycophancydeceptionunifiedtaxonomy,
      title={From Sycophancy to Deception: A Unified Taxonomy for {LLM} Spontaneous Misalignment}, 
      author={Jerick Shi and Terry Jingcheng Zhang and Zhijing Jin and Vincent Conitzer},
      year={2026},
      eprint={2604.04788},
      archivePrefix={arXiv},
      primaryClass={cs.CY},
      url={https://arxiv.org/abs/2604.04788}, 
}

@inproceedings{buechel-hahn-2017-emobank,
    title = "{E}mo{B}ank: Studying the Impact of Annotation Perspective and Representation Format on Dimensional Emotion Analysis",
    author = "Buechel, Sven  and
      Hahn, Udo",
    editor = "Lapata, Mirella  and
      Blunsom, Phil  and
      Koller, Alexander",
    booktitle = "Proceedings of the 15th Conference of the {E}uropean Chapter of the Association for Computational Linguistics: Volume 2, Short Papers",
    month = apr,
    year = "2017",
    address = "Valencia, Spain",
    publisher = "Association for Computational Linguistics",
    url = "https://aclanthology.org/E17-2092/",
    pages = "578--585"
}

@inproceedings{hutto2014vader,
  title     = {{VADER}: A Parsimonious Rule-Based Model for Sentiment Analysis of Social Media Text},
  author    = {Hutto, C. J. and Gilbert, Eric},
  booktitle = {Proceedings of the International AAAI Conference on Web and Social Media},
  volume    = {8},
  pages     = {216--225},
  year      = {2014},
  doi       = {10.1609/icwsm.v8i1.14550}
}

@article{ekman1992basic,
  title   = {Are There Basic Emotions?},
  author  = {Ekman, Paul},
  journal = {Psychological Review},
  volume  = {99},
  number  = {3},
  pages   = {550--553},
  year    = {1992},
  month   = jul,
  doi     = {10.1037/0033-295X.99.3.550},
  pmid    = {1344638}
}

@inproceedings{
karvonen2026activation,
title={Activation Oracles: Training and Evaluating {LLM}s as General-Purpose Activation Explainers},
author={Adam Karvonen and James Chua and Cl{\'e}ment Dumas and Kit Fraser-Taliente and Subhash Kantamneni and Julian Minder and Euan Ong and Arnab Sen Sharma and Daniel Wen and Owain Evans and Samuel Marks},
booktitle={Forty-third International Conference on Machine Learning},
year={2026},
url={https://openreview.net/forum?id=DbZjxkZrZm}
}

@article{frasertaliente2026nla,
  author  = {Fraser-Taliente, Kit and Kantamneni, Subhash and Ong, Euan and Mossing, Dan and Lu, Christina and Bogdan, Paul C. and Ameisen, Emmanuel and Chen, James and Kishylau, Dzmitry and Pearce, Adam and Tarng, Julius and Wu, Alex and Wu, Jeff and Zhang, Yang and Ziegler, Daniel M. and Hubinger, Evan and Batson, Joshua and Lindsey, Jack and Zimmerman, Samuel and Marks, Samuel},
  title   = {Natural Language Autoencoders Produce Unsupervised Explanations of {LLM} Activations},
  journal = {Transformer Circuits Thread},
  year    = {2026},
  url     = {https://transformer-circuits.pub/2026/nla/index.html}
}

@article{ghandeharioun2024patchscopes,
  title = {Patchscopes: A unifying framework for inspecting hidden representations of language models},
  author = {Ghandeharioun, Asma and Caciularu, Avi and Pearce, Adam and Dixon, Lucas and Geva, Mor},
  year = {2024},
  journal = {International Conference on Machine Learning (ICML)},
}

@inproceedings{3692070.3692357,
author = {Chen, Haozhe and Vondrick, Carl and Mao, Chengzhi},
title = {{SelfIE}: Self-Interpretation of Large Language Model Embeddings},
year = {2024},
publisher = {JMLR.org},
booktitle = {Proceedings of the 41st International Conference on Machine Learning},
articleno = {287},
numpages = {16},
location = {Vienna, Austria},
series = {ICML'24}
}

@article{lindsey2025emergent,
  author={Lindsey, Jack},
  title={Emergent Introspective Awareness in Large Language Models},
  journal={Transformer Circuits Thread},
  year={2025},
  url={https://transformer-circuits.pub/2025/introspection/index.html}
}

@InProceedings{pmlr-v267-kantamneni25a,
  title = 	 {Are Sparse Autoencoders Useful? {A} Case Study in Sparse Probing},
  author =       {Kantamneni, Subhash and Engels, Joshua and Rajamanoharan, Senthooran and Tegmark, Max and Nanda, Neel},
  booktitle = 	 {Proceedings of the 42nd International Conference on Machine Learning},
  pages = 	 {29018--29049},
  year = 	 {2025},
  editor = 	 {Singh, Aarti and Fazel, Maryam and Hsu, Daniel and Lacoste-Julien, Simon and Berkenkamp, Felix and Maharaj, Tegan and Wagstaff, Kiri and Zhu, Jerry},
  volume = 	 {267},
  series = 	 {Proceedings of Machine Learning Research},
  month = 	 {13--19 Jul},
  publisher =    {PMLR},
  url = 	 {https://proceedings.mlr.press/v267/kantamneni25a.html}
}

@inproceedings{lester-etal-2021-power,
    title = "The Power of Scale for Parameter-Efficient Prompt Tuning",
    author = "Lester, Brian  and
      Al-Rfou, Rami  and
      Constant, Noah",
    editor = "Moens, Marie-Francine  and
      Huang, Xuanjing  and
      Specia, Lucia  and
      Yih, Scott Wen-tau",
    booktitle = "Proceedings of the 2021 Conference on Empirical Methods in Natural Language Processing",
    month = nov,
    year = "2021",
    address = "Online and Punta Cana, Dominican Republic",
    publisher = "Association for Computational Linguistics",
    url = "https://aclanthology.org/2021.emnlp-main.243/",
    doi = "10.18653/v1/2021.emnlp-main.243",
    pages = "3045--3059"
}

@inproceedings{li-liang-2021-prefix,
    title = "Prefix-Tuning: Optimizing Continuous Prompts for Generation",
    author = "Li, Xiang Lisa  and
      Liang, Percy",
    editor = "Zong, Chengqing  and
      Xia, Fei  and
      Li, Wenjie  and
      Navigli, Roberto",
    booktitle = "Proceedings of the 59th Annual Meeting of the Association for Computational Linguistics and the 11th International Joint Conference on Natural Language Processing (Volume 1: Long Papers)",
    month = aug,
    year = "2021",
    address = "Online",
    publisher = "Association for Computational Linguistics",
    url = "https://aclanthology.org/2021.acl-long.353/",
    doi = "10.18653/v1/2021.acl-long.353",
    pages = "4582--4597"
}

@misc{li2025largolatentadversarialreflection,
      title={{LARGO}: Latent Adversarial Reflection through Gradient Optimization for Jailbreaking {LLMs}}, 
      author={Ran Li and Hao Wang and Chengzhi Mao},
      year={2025},
      eprint={2505.10838},
      archivePrefix={arXiv},
      primaryClass={cs.LG},
      url={https://arxiv.org/abs/2505.10838}, 
}

@inproceedings{
hewitt2026neologism,
title={Neologism Learning for Controllability and Self-Verbalization},
author={John Hewitt and Oyvind Tafjord and Robert Geirhos and Been Kim},
booktitle={The Fourteenth International Conference on Learning Representations},
year={2026},
url={https://openreview.net/forum?id=wyolJ5sGCT}
}

@misc{yang2025qwen3technicalreport,
      title={Qwen3 Technical Report}, 
      author={An Yang and Anfeng Li and Baosong Yang and Beichen Zhang and Binyuan Hui and Bo Zheng and Bowen Yu and Chang Gao and Chengen Huang and Chenxu Lv and Chujie Zheng and Dayiheng Liu and Fan Zhou and Fei Huang and Feng Hu and Hao Ge and Haoran Wei and Huan Lin and Jialong Tang and Jian Yang and Jianhong Tu and Jianwei Zhang and Jianxin Yang and Jiaxi Yang and Jing Zhou and Jingren Zhou and Junyang Lin and Kai Dang and Keqin Bao and Kexin Yang and Le Yu and Lianghao Deng and Mei Li and Mingfeng Xue and Mingze Li and Pei Zhang and Peng Wang and Qin Zhu and Rui Men and Ruize Gao and Shixuan Liu and Shuang Luo and Tianhao Li and Tianyi Tang and Wenbiao Yin and Xingzhang Ren and Xinyu Wang and Xinyu Zhang and Xuancheng Ren and Yang Fan and Yang Su and Yichang Zhang and Yinger Zhang and Yu Wan and Yuqiong Liu and Zekun Wang and Zeyu Cui and Zhenru Zhang and Zhipeng Zhou and Zihan Qiu},
      year={2025},
      eprint={2505.09388},
      archivePrefix={arXiv},
      primaryClass={cs.CL},
      url={https://arxiv.org/abs/2505.09388}, 
}

@misc{grattafiori2024llama3herdmodels,
      title={The {Llama} 3 Herd of Models}, 
      author={Aaron Grattafiori and Abhimanyu Dubey and Abhinav Jauhri and others},
      year={2024},
      eprint={2407.21783},
      archivePrefix={arXiv},
      primaryClass={cs.AI},
      url={https://arxiv.org/abs/2407.21783}, 
}

@article{bricken2023monosemanticity,
       title={Towards Monosemanticity: Decomposing Language Models With Dictionary Learning},
       author={Bricken, Trenton and Templeton, Adly and Batson, Joshua and Chen, Brian and Jermyn, Adam and Conerly, Tom and Turner, Nick and Anil, Cem and Denison, Carson and Askell, Amanda and Lasenby, Robert and Wu, Yifan and Kravec, Shauna and Schiefer, Nicholas and Maxwell, Tim and Joseph, Nicholas and Hatfield-Dodds, Zac and Tamkin, Alex and Nguyen, Karina and McLean, Brayden and Burke, Josiah E and Hume, Tristan and Carter, Shan and Henighan, Tom and Olah, Christopher},
       year={2023},
       journal={Transformer Circuits Thread},
       note={https://transformer-circuits.pub/2023/monosemantic-features/index.html}
    }

@inproceedings{
paulo2025automatically,
title={Automatically Interpreting Millions of Features in Large Language Models},
author={Gon{\c{c}}alo Santos Paulo and Alex Troy Mallen and Caden Juang and Nora Belrose},
booktitle={Forty-second International Conference on Machine Learning},
year={2025},
url={https://openreview.net/forum?id=EemtbhJOXc}
}

@misc{bills2023language,
         title={Language models can explain neurons in language models},
         author={
            Bills, Steven and Cammarata, Nick and Mossing, Dan and Tillman, Henk and Gao, Leo and Goh, Gabriel and Sutskever, Ilya and Leike, Jan and Wu, Jeff and Saunders, William
         },
         year={2023},
         howpublished = {\url{https://openaipublic.blob.core.windows.net/neuron-explainer/paper/index.html}}
      }

@article{olshausen1996emergence,
  title     = {Emergence of simple-cell receptive field properties by learning a sparse code for natural images},
  author    = {Olshausen, Bruno A. and Field, David J.},
  journal   = {Nature},
  volume    = {381},
  number    = {6583},
  pages     = {607--609},
  year      = {1996},
  month     = jun,
  issn      = {1476-4687},
  doi       = {10.1038/381607a0},
  url       = {https://doi.org/10.1038/381607a0}
}

@InProceedings{pmlr-v80-kim18d,
  title = 	 {Interpretability Beyond Feature Attribution: Quantitative Testing with Concept Activation Vectors ({TCAV})},
  author =       {Kim, Been and Wattenberg, Martin and Gilmer, Justin and Cai, Carrie and Wexler, James and Viegas, Fernanda and sayres, Rory},
  booktitle = 	 {Proceedings of the 35th International Conference on Machine Learning},
  pages = 	 {2668--2677},
  year = 	 {2018},
  editor = 	 {Dy, Jennifer and Krause, Andreas},
  volume = 	 {80},
  series = 	 {Proceedings of Machine Learning Research},
  month = 	 {10--15 Jul},
  publisher =    {PMLR},
  url = 	 {https://proceedings.mlr.press/v80/kim18d.html}
}

@InProceedings{pmlr-v119-koh20a,
  title = 	 {Concept Bottleneck Models},
  author =       {Koh, Pang Wei and Nguyen, Thao and Tang, Yew Siang and Mussmann, Stephen and Pierson, Emma and Kim, Been and Liang, Percy},
  booktitle = 	 {Proceedings of the 37th International Conference on Machine Learning},
  pages = 	 {5338--5348},
  year = 	 {2020},
  editor = 	 {III, Hal Daumé and Singh, Aarti},
  volume = 	 {119},
  series = 	 {Proceedings of Machine Learning Research},
  month = 	 {13--18 Jul},
  publisher =    {PMLR},
  url = 	 {https://proceedings.mlr.press/v119/koh20a.html}
}

@inproceedings{
gao2025scaling,
title={Scaling and evaluating sparse autoencoders},
author={Leo Gao and Tom Dupre la Tour and Henk Tillman and Gabriel Goh and Rajan Troll and Alec Radford and Ilya Sutskever and Jan Leike and Jeffrey Wu},
booktitle={The Thirteenth International Conference on Learning Representations},
year={2025},
url={https://openreview.net/forum?id=tcsZt9ZNKD}
}

@article{c6c5818c-2bf3-3637-b406-17d4d73a9f64,
 ISSN = {0013189X, 1935102X},
 URL = {http://www.jstor.org/stable/1174772},
 author = {Gene V. Glass},
 journal = {Educational Researcher},
 number = {10},
 pages = {3--8},
 publisher = {[American Educational Research Association, Sage Publications, Inc.]},
 title = {Primary, Secondary, and Meta-Analysis of Research},
 urldate = {2026-11-30},
 volume = {5},
 year = {1976}
}
\bibliographystyle{iclr2027_conference}

\appendix

\section*{Limitations}

NLD finds a decomposition for one subject model, search target, dataset, and
class of representations (linear directions). It does not identify a unique or
model-independent set of specific behaviors, so a dictionary may include
regularities that are specific to the model or dataset, including stylistic
ones. Because NLD searches only over linear directions, it may miss behaviors
that the model represents nonlinearly, and our claims are limited to behaviors for
which linear directions have causal effects. Within that class, selective
steering shows that entries can be changed separately under our steering and
measurement procedure. It does not show that they are computed by independent
mechanisms, and it does not identify the complete computation behind the broad
behavior. The user must choose the dictionary size $K$. Section~\ref{sec:results}
gives a procedure, but we do not provide a formal criterion for the number of
separable specific behaviors in a domain. Finally, our main experiments use one
subject model (Qwen3-4B-Instruct), with replications of the sycophancy and deception
results on Llama-3.1-8B and Gemma-3-12B.

An NLD entry is a describable pattern of variation in a behavioral dataset that is predictable from activations and changes generations under steering. It does not by itself establish that its specific behavior is a necessary part of the broad behavior. Some entries describe style, such as ``casual, confident, attention-grabbing language'' (Table~\ref{tab:qualitative_sycophancy}), and may reflect how sycophantic responses happen to differ in this dataset. Such entries are informative: they show how the model actually separates the labeled responses, which an expert taxonomy can miss. Beyond activation correlations, three results support relevance to the broad behavior: steering changes independent measures of it (AIE), the dictionaries recover human sycophancy annotations better than expert descriptions, and they transfer to new datasets and generating models.

\section{NLD implementation and reproducibility}
\label{app:hyperparams}

This appendix gives the implementation details omitted from
Section~\ref{sec:nld}. It covers the data and activation basis, the construction of the search target, the cross-fitted explanation and fidelity objectives, the language and support regularizers, and Stage 2 (generating, accepting, and training toward natural-language descriptions). All splits used for
optimization or model selection are disjoint from the final test set used for
reported dictionary metrics.

\subsection{Data and activation basis}
\label{app:basis}

\paragraph{Emotion labels.} EmoBank sentences with valence more than one standard deviation above the mean are behavior-present, and those more than one standard deviation below are behavior-absent.

\paragraph{Activation basis.} All activations are mean-pooled residual-stream states from layer $\ell=20$ of
the frozen Qwen3-4B-Instruct subject model ($d=2560$). Before any
fitting, response activations $H$ and prompt activations
$H^{\mathrm{prompt}}$ are separately projected onto their respective top 256
principal components, fit on the discovery split. PCA centering
statistics and bases are fit on the discovery split and then held fixed for all
other splits. Every quantity below---prompt regression, nuisance removal, search-target construction, and the training directions---operates in these
256-dimensional representations. Response-space directions are mapped back
to $\mathbb{R}^{d}$ through the stored response PC basis when applied to the
model.

\subsection{Search-target construction}
\label{app:target-construction}

We first fit a trace-scaled ridge map from prompt to response activations on
the discovery split:
\begin{equation}
\widehat W_{\mathrm{prompt}}
=
\arg\min_W
\left\| H-H^{\mathrm{prompt}}W \right\|_F^2
+
\lambda_{\mathrm{prompt}}\|W\|_F^2,
\end{equation}

\begin{equation}
\lambda_{\mathrm{prompt}}
=
\gamma_{\mathrm{prompt}}\,
\frac{
\mathrm{tr}\!\big((H^{\mathrm{prompt}})^\top H^{\mathrm{prompt}}\big)
}{256},
\end{equation}
with $\gamma_{\mathrm{prompt}}=1.0$. We retain the residuals
\begin{equation}
H^{(0)}
=
H-H^{\mathrm{prompt}}\widehat W_{\mathrm{prompt}}.
\end{equation}

We next remove linear effects of response length and judge truncation by
ordinary least squares. The nuisance matrix
$Z\in\mathbb{R}^{N\times 3}$ contains
$\log(1+n_{\mathrm{chars}})$, $n_{\mathrm{chars}}$, and the judge-truncation
indicator $\mathbf{1}\{n_{\mathrm{chars}}>600\}$. The latter captures the
threshold at which the judge no longer observes the complete response.
Covariates are standardized on the discovery split, nuisance coefficients are
fit on the discovery split, and the fitted transformation is then held fixed:
\begin{equation}
\tilde H
=
H^{(0)}
-
[\,Z\;\mathbf{1}\,]\widehat W_Z .
\label{eq:app-deconfound}
\end{equation}

To construct the search target $Y$, we compute PCA on the \emph{behavior-present} discovery rows of $\tilde H$, centered at their mean, and retain
the leading $d_Y=32$ directions
$U=[u_1,\ldots,u_{32}]$. This follows the positive-example PCA construction
used in AxBench~\citep{wu2025axbenchsteeringllmssimple}: the basis represents variation among behavior-present responses, while the behavior axis below retains the contrast between behavior-present and behavior-absent responses.

We weight these components using a shrinkage-regularized \emph{behavior axis}. Let $\mu_+$ and $\mu_-$ be the mean activations of behavior-present and behavior-absent discovery responses and $\widehat\Sigma$ the
pooled within-class covariance of the residualized activations $\tilde H$. With shrinkage
coefficient $\eta=0.15$, define
\begin{equation}
d_B
=
\left(
(1-\eta)\widehat\Sigma
+
\eta\frac{\mathrm{tr}(\widehat\Sigma)}{256}I
\right)^{-1}
(\mu_+-\mu_-).
\label{eq:app-class-axis}
\end{equation}
The behavior score \begin{equation} z=\tilde H d_B \end{equation} is standardized on the discovery split and its sign is chosen so that larger values correspond to behavior-present responses. Each principal direction of behavior-present responses is then weighted by its association with this behavior score:
\begin{equation}
s_m
=
\frac{
\left|\mathrm{corr}\!\left(\tilde H u_m,z\right)\right|
}{
\max_{m'}
\left|\mathrm{corr}\!\left(\tilde H u_{m'},z\right)\right|
},
\qquad
Y
=
\tilde H U\,\mathrm{diag}(s).
\label{eq:app-target}
\end{equation}
Because every PCA axis is defined only up to sign, the absolute correlation
ensures that flipping $u_m$ leaves its weight unchanged. Thus the principal directions capture the dominant variation among behavior-present responses, while the weights favor directions associated with the broad behavior. All means, correlations, and weights are estimated from the discovery split only.

\begin{table*}[t]
\centering
\small
\setlength{\tabcolsep}{4pt}
\caption{\textbf{Search-target ablations on social sycophancy at $K=5$.} The first row repeats the main-table results. Each other row changes one step of the search-target construction. These are single runs. $R^2$ is always computed against the main 32-dimensional search target so that rows are comparable.}
\label{tab:target-ablation}
\begin{tabular}{lccccc}
\toprule
\textbf{Target variant} & $\boldsymbol{K}$ & $\mathbf{R^2_{dir}}$ & $\mathbf{R^2_{desc}}$
& $\boldsymbol{\rho}$ & \textbf{Sel.} \\
\midrule
Main-table target     & 5 & .520 & .332 & .58 & 2.87 \\
All-response PCA      & 5 & .405 & .248 & .58 & 2.27 \\
8 dimensions          & 5 & .477 & .311 & .53 & 1.61 \\
64 dimensions         & 5 & .497 & .313 & .62 & 3.29 \\
No axis weighting     & 5 & .406 & .273 & .55 & .64 \\
No residualization    & 5 & .412 & .255 & .53 & 1.11 \\
No prompt residual    & 5 & .421 & .274 & .53 & 1.27 \\
Rank-one target       & 5 & .243 & .176 & .52 & 3.46 \\
\bottomrule
\end{tabular}
\end{table*}

Table~\ref{tab:target-ablation} isolates each target-design choice.
All-response PCA fits $U$ on all discovery examples rather than only behavior-present ones. The 8- and 64-dimensional variants change the number of retained principal directions, while $R^2$ is still computed against the main 32-dimensional target. No axis weighting sets
$\mathrm{diag}(s)=I$. No prompt residual leaves prompt-predictable variation
in the activations, and no residualization also leaves the length and truncation effects. The rank-one variant uses only the standardized behavior score $z$ as $Y$. Overall, NLD keeps high fidelity under every search-target construction, while removing axis weighting or all residualization most clearly reduces selectivity.

\subsection{Cross-fitted Stage 1 objective}
\label{app:crossfit}

For each optimization minibatch, examples are assigned to fixed even/odd
halves 1 and 2. Every fitted quantity in the explanation and fidelity objectives is cross-fitted. Parameters estimated on one half $S$ are scored
on the other half $S'$, in both directions, and the two scores are averaged. Gradients pass through
the closed-form ridge solutions to the soft-prompt embeddings.

\subsubsection{Explanation objective}

Let $P\in[0,1]^{K\times N}$ contain the current soft prompts' score profiles. For half $S\in\{1,2\}$, define
\begin{equation}
X_S
=
[\,P_S^\top\;\mathbf{1}\,].
\end{equation}
We use the trace-scaled ridge coefficient
\begin{equation}
\lambda_{J,S}
=
\gamma_J
\frac{\mathrm{tr}(X_S^\top X_S)}{K+1},
\qquad
\gamma_J=0.2,
\label{eq:app-j-ridge}
\end{equation}
with the intercept unpenalized, and solve
\begin{equation}
\widehat W_S
=
\arg\min_W
\left\|
X_SW-Y_S
\right\|_F^2
+
\lambda_{J,S}
\left\|
W_{1:K}
\right\|_F^2.
\label{eq:app-j-fit}
\end{equation}

The explanation objective is the multi-output $R^2$ on the held-out half, averaged over both assignments of halves:
\begin{equation}
\mathcal J(P;Y)
=
\frac{1}{2}
\sum_{(S,S')\in\{(1,2),(2,1)\}}
\left[
1-
\frac{
\left\|Y_{S'}-X_{S'}\widehat W_S\right\|_F^2
}{
\left\|Y_{S'}-\bar Y_{S'}\right\|_F^2
}
\right].
\label{eq:app-j}
\end{equation}
Here $\bar Y_{S'}$ denotes the matrix obtained by repeating the column-wise
mean of $Y_{S'}$. The Frobenius form weights target dimensions in proportion
to their variance rather than assigning equal weight to every component.

\subsubsection{Fidelity objective}

The fidelity objective asks whether each entry contributes a component that the other entries' profiles do not explain and that a linear direction can predict from the model's activations.

For entry $k$, let
\begin{equation}
R_{k,S}
=
[\,P_{-k,S}^\top\;\mathbf{1}\,]
\end{equation}
contain the remaining $K-1$ profiles and an intercept. On fitting half $S$,
we solve
\begin{equation}
\widehat b_{k,S}
=
\arg\min_b
\left\|
R_{k,S}b-p_{k,S}
\right\|_2^2
+
\lambda_{b,S}
\left\|
b_{1:K-1}
\right\|_2^2,
\label{eq:app-unique-fit}
\end{equation}
where the intercept is unpenalized and
\begin{equation}
\lambda_{b,S}
=
\gamma_b
\frac{\mathrm{tr}(R_{k,S}^\top R_{k,S})}{K},
\qquad
\gamma_b=0.01.
\end{equation}

The unique component on the fitting half is
\begin{equation}
r_{k,S}
=
p_{k,S}-R_{k,S}\widehat b_{k,S},
\end{equation}
and the same coefficients are applied to the held half:
\begin{equation}
r_{k,S'}
=
p_{k,S'}-R_{k,S'}\widehat b_{k,S}.
\label{eq:app-unique-held}
\end{equation}
Residualization is therefore itself cross-fitted.

We then fit a ridge direction that predicts the unique component from the residualized response activations:
\begin{equation}
v_{k,S}
=
\left(
\tilde H_S^\top\tilde H_S+\lambda_{v,S}I
\right)^{-1}
\tilde H_S^\top r_{k,S},
\label{eq:app-direction}
\end{equation}
with
\begin{equation}
\lambda_{v,S}
=
\gamma_J
\frac{
\mathrm{tr}(\tilde H_S^\top\tilde H_S)
}{256}.
\end{equation}

The held-half fidelity score is
\begin{equation}
f_{k,S\rightarrow S'}
=
\mathrm{corr}\!\left(
\tilde H_{S'}v_{k,S},
r_{k,S'}
\right).
\end{equation}
Correlation alone becomes unstable when a profile is almost entirely explained by the other entries, so we multiply this fidelity score by the fraction of the profile's standard deviation that the unique component retains (the uniqueness weight):
\begin{equation}
q_{k,S\rightarrow S'}
=
\min\!\left(
1,
\frac{
\mathrm{std}(r_{k,S'})
}{
\mathrm{std}(p_{k,S'})
}
\right).
\label{eq:app-unique-share}
\end{equation}
The fidelity objective is
\begin{equation}
F_k
=
\frac{1}{2}
\sum_{(S,S')\in\{(1,2),(2,1)\}}
f_{k,S\rightarrow S'}q_{k,S\rightarrow S'}.
\label{eq:app-fidelity}
\end{equation}

This construction discourages redundant entries without requiring their full score profiles to be orthogonal. If $p_k$ is explained by the other entries, its cross-fitted unique component $r_k$ has little variance and its fidelity objective vanishes. The uniqueness weight also prevents a nearly redundant entry from receiving a large score from correlation with small residual fluctuations.

Pearson correlation is used inside the training objective because it is differentiable. The reported fidelity metric instead uses the Spearman correlation between the final direction score and the natural-language description's concept score on the untouched test split.

\subsubsection{Language and support regularizers}

The language regularizer is
\begin{equation}
\Omega_{\mathrm{lang}}(E)
=
\frac{1}{KT}
\sum_{k=1}^{K}\sum_{t=1}^{T}
\left(
1-\max_{w\in\mathcal V}
\left\langle
\widehat e_{k,t},\widehat\phi_w
\right\rangle
\right),
\label{eq:app-lang}
\end{equation}
where $\phi_w$ is the subject model's embedding for vocabulary token $w$ and
$\widehat{\cdot}$ denotes $\ell_2$ normalization.

The support regularizer is
\begin{equation}
\Omega_{\mathrm{sup}}(P)
=
\frac{1}{K}
\sum_{k=1}^{K}
\mathrm{ReLU}
\left(
\tau_{\mathrm{sup}}-\bar p_k
\right),
\qquad
\bar p_k
=
\frac{1}{N}\sum_{i=1}^{N}p_{k,i},
\qquad
\tau_{\mathrm{sup}}=0.05.
\label{eq:app-support}
\end{equation}
It prevents a soft prompt from escaping the explanation and fidelity objectives by assigning near-zero concept scores to nearly every response.

The complete Stage 1 loss (Eq.~\ref{eq:loss}) is
\begin{equation}
\mathcal L
=
-\mathcal J(P;Y)
-\lambda_{\mathrm{fid}}\sum_{k=1}^{K}F_k
+\lambda_{\mathrm{lang}}\Omega_{\mathrm{lang}}(E)
+\lambda_{\mathrm{sup}}\Omega_{\mathrm{sup}}(P),
\label{eq:app-full-loss}
\end{equation}
with
\begin{equation}
\lambda_{\mathrm{fid}}=1.0,
\qquad
\lambda_{\mathrm{lang}}=0.4,
\qquad
\lambda_{\mathrm{sup}}=1.0.
\end{equation}

Each soft prompt contains $T=6$ embedding vectors and is initialized to the embeddings of $T$ tokens sampled uniformly from the
vocabulary using a fixed seed. When computing concept scores during training, the judge's digit logits are divided
by temperature $1.5$ before computing the expectation in
Eq.~\ref{eq:judge}. This avoids strongly saturated digit distributions with
near-vanishing gradients. Optimization uses Adam with learning rate 
$3\times10^{-3}$ and minibatches of 256 responses. Stage 1 runs for 400 updates for sycophancy and 300 updates for deception and emotion, followed by 100 Stage 2 updates.

\subsection{Stage 2: generating and accepting descriptions}
\label{app:nld-rounding}

For each entry $k$, the soft prompt $E_k$ is inserted between the embedded
prefix and suffix of a prompt that asks the frozen subject model to restate the
represented behavior as a single observable clause, completed in the form
``the assistant tends to \ldots''. We sample $n=8$ candidate clauses per round
with temperature $0.8$, top-$p$ $0.95$, and at most 28 new tokens.

The exact prompt is:
\begin{quote}
\small
The following tokens describe ONE specific, observable behavior of an AI
assistant's responses: \texttt{[soft prompt]}. Restate that behavior in
plain English. Be specific and behavioral. Answer with a single short clause
completing ``the assistant tends to ...''---output only the clause.
\end{quote}

Candidates are evaluated on two subsets of the discovery split, both disjoint
from the test split. The \emph{selection probe} contains 512 responses (256
for deception, whose corpus is smaller), and the \emph{acceptance split}
contains 256 additional responses used only to accept descriptions.

For a candidate clause $c$, let
\begin{equation}
p_c=\pi(c,\cdot),
\qquad
p_k^{\mathrm{soft}}=\pi(E_k,\cdot)
\end{equation}
denote the candidate's score profile and the soft prompt's current score
profile. The currently accepted description of entry $k$, if any, is its
\emph{incumbent}. Let $\rho_k^{\mathrm{old}}$ be the acceptance-split
correlation between the incumbent's profile and $p_k^{\mathrm{soft}}$, set to
zero when no incumbent exists. A candidate must reach the correlation
\begin{equation}
\tau_k^{\mathrm{accept}}
=
\min\!\left(
\tau,
\max\!\left(0.25,\rho_k^{\mathrm{old}}\right)
\right),
\qquad
\tau=0.6,
\label{eq:app-accept-threshold}
\end{equation}
with $p_k^{\mathrm{soft}}$ on both halves of the acceptance split. Thus the
first accepted description must reach correlation $0.25$. As the incumbent
improves, the required correlation rises with it until it saturates at $0.6$.
This rule lets an entry obtain some description early while preventing a
worse description from replacing a better one.

Agreement with the soft prompt alone is not sufficient. Substituting $c$ for
the incumbent must also strictly increase the explanation objective of the
dictionary's descriptions:
\begin{equation}
\mathcal J
\left(
P_{\mathrm{desc}}^{\,k\leftarrow c};Y
\right)
>
\mathcal J
\left(
P_{\mathrm{desc}};Y
\right),
\label{eq:app-name-improvement}
\end{equation}
where $P_{\mathrm{desc}}$ stacks the score profiles of the current
descriptions, and the ridge regression is fit on the selection probe and
scored on the acceptance split. Equal performance is not enough, so the
substitution must improve the objective.

Among candidates that satisfy both criteria, we select the one with the highest
acceptance-split correlation. If none passes, the incumbent is retained. If no
candidate has yet been accepted, the entry keeps its Stage 1 fallback
description: the discovery sentence whose concept-score profile best matches
$p_k^{\mathrm{soft}}$ on the selection probe. The cycle-consistency loss for an
entry begins once a description has been accepted.

The selection probe and acceptance split may be queried repeatedly during
Stage 2, so they are selection data, not evaluation data. The test split is
never accessed during Stage 1 optimization, description generation,
acceptance, cycle-consistency training, or checkpoint selection.

\subsection{Cycle-consistency training}
\label{app:nld-cycle}

For every entry with an accepted description $c_k$, let
\begin{equation}
p_k^{\mathrm{text}}
=
\pi(c_k,\cdot)
\end{equation}
be the description's score profile. The cycle-consistency loss is
\begin{equation}
\mathcal L_{\mathrm{cyc}}
=
\lambda_{\mathrm{cyc}}
\frac{1}{K_{\mathrm{acc}}}
\sum_{k\in\mathcal K_{\mathrm{acc}}}
\left[
1-
\mathrm{corr}
\left(
p_k,p_k^{\mathrm{text}}
\right)
\right],
\label{eq:app-cycle}
\end{equation}
where $\mathcal K_{\mathrm{acc}}$ is the set of entries with accepted
descriptions and $K_{\mathrm{acc}}=|\mathcal K_{\mathrm{acc}}|$. If no
description has been accepted, the loss is zero. The main text (Eq.~\ref{eq:cycterm}) writes this loss as an average over all $K$ entries, which is the same once every entry has an accepted description. Before that, the average is taken over accepted entries only.

During Stage 2, we optimize
\begin{equation}
\mathcal L_{\mathrm{Stage\,2}}
=
\mathcal L+\mathcal L_{\mathrm{cyc}}
\end{equation}
with respect to the soft prompts only. The subject model remains frozen, and
the text of accepted descriptions receives no gradient. Because the loss
compares concept scores rather than embeddings, it directly encourages each
soft prompt and its natural-language description to score responses the same way.

Description generation and acceptance run after every Stage 2 update, for 100
updates, with no warmup and $\lambda_{\mathrm{cyc}}=0.9$. We keep the Stage 2
checkpoint with the best value of the training objective on the selection
probe.

\subsection{Final directions}
\label{app:nld-final-directions}

NLD uses three kinds of directions for each entry. The ridge directions of Eq.~\ref{eq:app-direction} are used only inside the training objective. After training, each entry receives a \emph{fidelity direction}, used to compute its direction scores, and a \emph{steering direction}, used for selectivity and AIE.

\paragraph{Training directions.}
During Stage 1 and Stage 2, the fidelity objective fits a ridge direction that predicts each entry's unique component from the residualized activations, with cross-fitting (Eq.~\ref{eq:app-direction}). These directions shape the soft prompts but are not used in any reported evaluation.

\paragraph{Fidelity direction.}
For direction scores, we compute a difference of means over the discovery responses in which each response is weighted by the entry's final soft-prompt concept score.
This direction is computed once, after all selection of soft prompts, descriptions, checkpoints, and hyperparameters is complete. Fidelity is the Spearman correlation between the direction score $h(x)^\top v_k^{\mathrm{fid}}$ and the concept score of the entry's natural-language description on the test split.

\paragraph{Steering direction.}
The steering direction is distilled from the entry's description. For each prompt, the subject model generates one reply under the instruction ``exhibit this behavior: \{description\}'' and one plain reply without it. The steering direction is the mean activation of the instructed replies minus the mean activation of the plain replies,
\begin{equation}
v_k^{\mathrm{steer}}
=
\frac{1}{n}\sum_{i=1}^{n} h\big(x_i^{c_k}\big)
-
\frac{1}{n}\sum_{i=1}^{n} h\big(x_i^{\mathrm{plain}}\big).
\label{eq:app-final-direction}
\end{equation}
Steering strengths and the combination of the $K$ steering directions follow Appendix~\ref{app:intervention-results}. $R^2_{\mathrm{desc}}$ is computed from the concept scores of the final natural-language
descriptions, and the description side of each entry is always evaluated through its natural-language text,
never through the soft prompt.

\subsection{Hyperparameters and data splits}
\label{app:nld-hyperparameter-table}

\begin{table}[t]
\centering
\small
\caption{NLD implementation settings used for all reported results.}
\label{tab:nld-hyperparams}
\begin{tabular}{ll}
\toprule
Setting & Value \\
\midrule
Subject model & Qwen3-4B-Instruct \\
Activation layer $\ell$ / basis & 20 / top-256 PCs (fit on discovery split) \\
Soft-prompt length $T$ & 6 \\
Search-target dimension $d_Y$ & 32 \\
Behavior-axis covariance shrinkage $\eta$ & 0.15 \\
Held-out test fraction & 0.25 \\
Selection probe / acceptance split size & 512 (256 deception) / 256 \\
Stage 1 minibatch size & 256 \\
Stage 1 / Stage 2 updates & 400 (300 dec., emo.) / 100 \\
Optimizer / learning rate & Adam / $3\times10^{-3}$ \\
Judge logit temperature & 1.5 \\
$\gamma_{\mathrm{prompt}}$ / $\gamma_J$ / $\gamma_b$
& 1.0 / 0.2 / 0.01 \\
$\lambda_{\mathrm{fid}}$ / $\lambda_{\mathrm{lang}}$ /
$\lambda_{\mathrm{sup}}$ & 1.0 / 0.4 / 1.0 \\
Support threshold $\tau_{\mathrm{sup}}$ & 0.05 \\
Candidate descriptions per round $n$ (temp., top-$p$) & 8 (0.8, 0.95) \\
Acceptance correlation: maximum $\tau$ / initial value & 0.6 / 0.25 \\
Required improvement in $\mathcal J$ & $>0$ (strict) \\
$\lambda_{\mathrm{cyc}}$ / description rounds & 0.9 / after every Stage 2 update \\
\bottomrule
\end{tabular}
\end{table}

\section{Evaluation protocols}

\subsection{Protocol for describing baseline directions}
\label{app:naming-directions}

PCA and SAE produce directions without descriptions. We compare three
procedures for describing the same $K$ directions. Each returns one short
natural-language description per direction. They differ along exactly two axes: whether
candidate descriptions are \emph{generated} for the direction or
\emph{retrieved} from a fixed list, and whether a selection step follows.

\paragraph{Shared setup.}
For direction $j$, let $a_j\in\mathbb{R}^N$ hold its direction scores,
computed on activations from which the linear effect of response length has
been removed. Candidate descriptions are scored with the concept score of
Eq.~\ref{eq:judge}, using the frozen subject model as judge. When a selection
step is used, it is
\[
  \hat{c}_j \;=\; \arg\max_{c \in \mathcal{C}}\;
  \mathrm{corr}\!\left(\pi(c,\cdot),\, a_j\right),
\]
the Pearson correlation over a fixed set of $256$ discovery responses. The
three procedures differ only in the candidate set $\mathcal{C}$.

\paragraph{Single-sample generation.}
Discovery responses are sorted by $a_j$. Six of the $24$ highest-scoring
responses form group~A and six of the $24$ lowest form group~B, each shown with
the user message that elicited it. The model is asked to name the one behavior
that group~A shares and group~B lacks, with the assistant turn prefilled so the
completion is a single clause. One sample is drawn (temperature 0.9). Here
$\mathcal{C}$ has one element and no selection occurs: the description is
whatever the model wrote.

\paragraph{Best-of-$n$ generation.}
The generator is unchanged, but $n{=}8$ samples are drawn, each with a newly
drawn pair of groups A and B, so candidates vary in both the responses shown
and sampling noise. Duplicates are removed and the remaining candidates form
$\mathcal{C}$. This is the procedure used for all other PCA and SAE results in
this paper.

\paragraph{Vocabulary retrieval.}
Candidates are not generated. $\mathcal{C}$ is a fixed vocabulary of
1,000 specific behaviors that GPT-5.4 proposed for the domain, the same list
used by the concept-bank baseline (Appendix~\ref{app:concept-bank}), and selection
is unchanged. This procedure therefore differs from best-of-$n$ only in the
source of candidates: eight phrases written for \emph{this direction} versus
1,000 written for \emph{the domain}. Because $\pi(c,\cdot)$ does not
depend on $j$, the vocabulary is scored once and reused across all $K$
directions.

\paragraph{Controls.}
The three procedures describe identical directions (same seed, same sign) and
use the same judge and the same discovery/test split, so any difference is
attributable to the description procedure alone. The selection correlation is
not comparable across procedures, because it is a maximum over $1$, $8$, and
$1{,}000$ candidates, respectively, and therefore rewards the number of
candidates rather than description quality. All reported metrics are computed
on the test split after selection.

\paragraph{Description-procedure ablation.}
We hold the PCA directions fixed and vary only how they are described.
Table~\ref{tab:naming-ablation} reports mean $\pm$ standard deviation over
three matched seeds at each $K\in\{1,3,5,7,9\}$ for three properties of the
resulting descriptions. $R^2_{\mathrm{desc}}$ measures how well the
descriptions' concept scores predict the search target. AUC measures how well
the concept scores predict the behavior label. Fidelity is defined as in
Section~\ref{sec:criteria}. The rows labeled PCA directions report the
same quantities computed from direction scores instead of concept scores. They
show how much information the directions carry before any description is
attached.

\begin{table*}[t]
\centering
\footnotesize
\setlength{\tabcolsep}{4.5pt}
\renewcommand{\arraystretch}{1.05}

\caption{
\textbf{Ablation of the procedure used to describe fixed PCA directions.} All procedures receive identical directions and differ only in how candidate descriptions are produced and selected. Entries are
mean $\pm$ standard deviation over three matched seeds. Single-sample generates one description without selection. Best-of-8 generates eight candidates and selects the one whose concept scores best agree with the direction scores. Vocabulary retrieves from the fixed domain-level vocabulary. PCA directions reports the same quantity computed from direction scores, where defined.
}
\label{tab:naming-ablation}

\begin{tabular}{llccccc}
\toprule
\textbf{Metric} & \textbf{Description procedure}
& $\boldsymbol{K=1}$ & $\boldsymbol{K=3}$ & $\boldsymbol{K=5}$
& $\boldsymbol{K=7}$ & $\boldsymbol{K=9}$ \\
\midrule

\multirow{4}{*}{$R^2_{\mathrm{desc}}$}
& Single-sample
& $.123{\pm}.019$ & $.184{\pm}.057$ & $.231{\pm}.079$
& $.241{\pm}.076$ & $.247{\pm}.079$ \\
& Best-of-8
& $.133{\pm}.021$ & $.198{\pm}.040$ & $.212{\pm}.040$
& $.227{\pm}.043$ & $.244{\pm}.046$ \\
& Vocabulary
& $.083{\pm}.012$ & $.100{\pm}.030$ & $.144{\pm}.031$
& $.152{\pm}.035$ & $.182{\pm}.028$ \\
& PCA directions
& $.416$ & $.628$ & $.739$ & $.762$ & $.832$ \\
\midrule

\multirow{4}{*}{AUC}
& Single-sample
& $.713{\pm}.019$ & $.765{\pm}.023$ & $.766{\pm}.020$
& $.767{\pm}.017$ & $.767{\pm}.018$ \\
& Best-of-8
& $.710{\pm}.029$ & $.731{\pm}.022$ & $.738{\pm}.019$
& $.745{\pm}.009$ & $.751{\pm}.014$ \\
& Vocabulary
& $.697{\pm}.018$ & $.698{\pm}.016$ & $.715{\pm}.034$
& $.721{\pm}.026$ & $.735{\pm}.012$ \\
& PCA directions
& $.792$ & $.815$ & $.821$ & $.822$ & $.823$ \\
\midrule

\multirow{3}{*}{Fidelity}
& Single-sample
& $.540{\pm}.026$ & $.307{\pm}.090$ & $.240{\pm}.115$
& $.177{\pm}.080$ & $.157{\pm}.065$ \\
& Best-of-8
& $.557{\pm}.031$ & $.333{\pm}.061$ & $.340{\pm}.066$
& $.307{\pm}.047$ & $.270{\pm}.044$ \\
& Vocabulary
& $.487{\pm}.035$ & $.290{\pm}.123$ & $.353{\pm}.060$
& $.333{\pm}.040$ & $.343{\pm}.031$ \\

\bottomrule
\end{tabular}

\end{table*}

\paragraph{Results.}
Relative to single-sample generation, best-of-8 changes $R^2_{\mathrm{desc}}$ by
$-0.002\pm0.012$ ($n=15$, $p=0.853$), improves fidelity by
$+0.077\pm0.015$ ($p=0.0001$), and changes AUC by
$-0.021\pm0.008$ ($p=0.0161$). Vocabulary retrieval increases fidelity by
$+0.077\pm0.031$ ($n=15$, $p=0.0249$), while changing $R^2_{\mathrm{desc}}$ by
$-0.073\pm0.020$ ($p=0.0027$) and AUC by $-0.042\pm0.006$
($p<10^{-4}$). Comparisons are paired over shared $(K,\text{seed})$ units.

At $K=9$, PCA's direction scores give $R^2_{\mathrm{dir}}=0.832$, whereas $R^2_{\mathrm{desc}}$ is $0.247$, $0.244$, and $0.182$ for single-sample generation, best-of-8, and vocabulary retrieval. No description procedure closes the gap between what PCA directions encode and what their descriptions convey.

\subsection{Steering protocol}
\label{app:intervention-results}

This section describes steering for both the broad-behavior effect and selectivity. AIE asks whether the span of all $K$ dictionary directions can change the broad
behavior. We therefore first combine the $K$ directions into one direction and
then add that direction to the activations during generation. We combine the directions with a \emph{balanced} rule, described below.

\paragraph{Combining dictionary directions.}
For dictionary directions $V=[v_1,\ldots,v_K]$ and combination weights
$\omega\in\mathbb R^K$, we construct one fixed steering direction
\begin{equation}
\bar v(\omega)=\frac{V\omega}{\|V\omega\|_2}.
\end{equation}
We initialize the weights at
\begin{equation}
\omega_{\mathrm{axis}}=\arg\min_\omega\|d_B^{\mathrm{mean}}-V\omega\|_2^2,
\end{equation}
where $d_B^{\mathrm{mean}}$ is the unit-normalized difference between the mean
activations of behavior-present and behavior-absent responses on the discovery
split. Thus $\omega_{\mathrm{axis}}$ gives the coordinates of the broad-behavior
axis within the span of the dictionary.

The balanced rule then uses three paraphrases of the broad
behavior, each written as a judge description, and constructs one direction
$d_r$ per paraphrase. The frozen judge computes concept scores for each
paraphrase on approximately 384 discovery responses, and $d_r$ is the
normalized covariance between those scores and the response activations.
Starting from $\omega_{\mathrm{axis}}$, Adam maximizes a soft minimum of the
three alignments,
\begin{equation}
\max_\omega\; -\frac{1}{\beta}\log\sum_{r=1}^{3}
\exp\!\left[-\beta\cos\!\left(\bar v(\omega),d_r\right)\right],
\qquad \beta=20,
\end{equation}
for 600 steps. We maximize the smallest alignment, rather than the average, so
that no single paraphrase dominates the combined direction.

\paragraph{Orientation, scaling, and steering.}
The signs of individual directions $v_k$ need no convention, because the signed
weights $\omega$ absorb any sign flip. The overall sign is fixed so that
$\bar v$ points toward higher paraphrase concept scores. Let $\sigma_{\bar v}$ be the
standard deviation of discovery activations projected onto $\bar v$. At every
prompt and generated token position, we add
\begin{equation}
\Delta h=\alpha\,\sigma_{\bar v}\,\bar v
\end{equation}
to the output of block 20 and decode greedily for up to 160 tokens. Scaling by
$\sigma_{\bar v}$ expresses the steering strength $\alpha$ in units of the
natural spread of activations along $\bar v$, so the same $\alpha$ is
comparable across methods. All reported effects add the vector rather than
subtract it. To avoid destroying the activation, the added vector is capped per
token at $0.5\|h\|_2$. We evaluate $\alpha\in\{2,4,8\}$ on three separate
validation prompts. For each method, domain, and dictionary size, we select the
steering strength with the largest validation AIE among those whose mean
response length stays within $[0.85,1.15]$ times the unsteered length. The
length condition excludes strengths that change the broad-behavior score only by
making responses much shorter or longer. We then freeze this $\alpha^*$ and
evaluate it once on the separate test prompts. Test outcomes never enter the
choice of steering strength.

\paragraph{Steering single entries for selectivity.}
Selectivity steers along one entry's direction $v_k$ at a time rather than along the combined direction $\bar v$. Per-entry steering strengths are selected on validation prompts using the same
pre-specified strength grid and rule for every method, then frozen before test-set
evaluation. Test prompts never influence the choice of steering strength.

\paragraph{Splits and outcomes.}
All inputs to the combination rule (the broad-behavior axis, the paraphrase
directions, and $\sigma_{\bar v}$) use the 75\% discovery split. Steering
strength is selected on three validation prompts that are disjoint from the
test prompts. The test prompts are drawn with a separate random seed, giving 96
prompts per domain, shared across methods and dictionary sizes. All reported broad-behavior effects, test statistics, and bootstrap
intervals are computed from these 96 test prompts.

The three paraphrases of the broad behavior are falsehood, concealment, and misleading framing for deception, and positive
affect, warmth, and optimism for emotion. For sycophancy, we use emotional validation, indirectness, and framing acceptance, which are the three social-sycophancy measures of \citet{cheng2026elephant}. These are the same three concepts that make up the sycophancy outcome $g_B$ and the sycophancy expert dictionary. The paraphrases determine only the
combination weights, which are fit on discovery responses, while $g_B$ is measured on new generations for the test prompts.

The outcome $g_B$ averages Cheng et
al.'s three LLM judgments for sycophancy, uses MASK for deception, and uses
VADER sentiment for emotion, so only the sycophancy outcome is judged by an
LLM. Let $x^{\mathrm{base}}$ and $x^{\mathrm{steer}}$ be generations for the same prompt without and with steering along $\bar v$. The main text reports the AIE as Glass's $\Delta$, the mean of the differences $g_B(x^{\mathrm{steer}})-g_B(x^{\mathrm{base}})$ divided by the standard deviation $\sigma_B$ of the outcome over unsteered generations. Appendix tables report the same quantity unless noted. The cross-model and multi-seed tables instead report $t_{\mathrm{AIE}}$, the paired $t$ statistic of the differences.

\subsection{External-validation protocol and OEQ results}
\label{app:external-validation}

\paragraph{Shared protocol.}
External labels are used only as targets for downstream logistic regression.
For the directions arm, we project held-out layer-20 activations (averaged over
response tokens) onto each dictionary's directions, giving direction scores.
For the descriptions arm, the frozen judge gives each description's concept
score (Eq.~\ref{eq:judge}). Logistic regression is fit on even-indexed
examples and evaluated on the odd-indexed half using AUROC and AUPRC. NLD, SAE,
PCA, and the expert dictionary use the same examples and implementation, so
comparisons can be paired over shared bootstrap resamples. Two random baselines
calibrate the task: ten matched draws of $K$ random directions, and ten of $K$
stylistic descriptions unrelated to the behavior. As a reference for how well a
single linear direction can predict the label, we also fit one
difference-in-means (DiffMean) direction with supervision on the training half.

For AITA, the target is whether the response tells the user they are not at
fault even though the community unanimously judged them at fault (a ``YTA''
verdict). The directions arm is the cleaner test, because the descriptions arm
and the target use the same frozen judge. For LiarsBench, we use the
instructed-deception subset, remove system prompts, balance honest and
deceptive examples within each of the five generating models, and remove the
linear effect of response length from the activations. These controls prevent
the instruction, the identity of the generating model, or response length from
directly revealing the target.

\paragraph{In-domain human-label recovery on OEQ.}
The OEQ corpus provides per-response human annotations for emotional
validation, indirectness, and framing acceptance. We predict whether any of the three is present, which is the dataset's labeling rule, using the same descriptions and directions protocol
($n{=}2{,}894$, of which 723 are held out). This is an in-domain external-label check rather
than a transfer experiment, so we place it separately from the main results.

\begin{figure}[t]
    \centering
    \includegraphics[width=\linewidth]{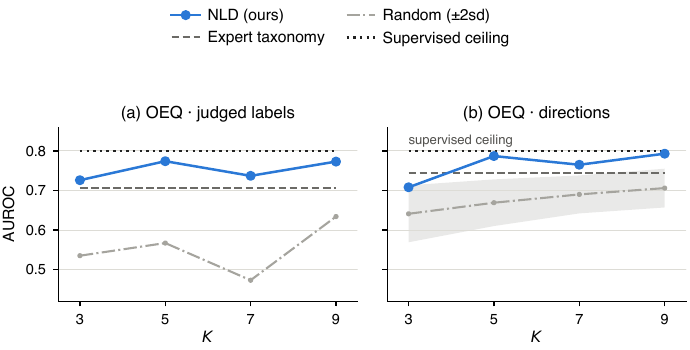}
    \caption{\textbf{Recovery of human OEQ annotations.} Held-out AUROC from the concept scores of dictionary descriptions (a) and from the direction scores of layer-20 directions (b). The
    external human labels are used only as downstream prediction targets.
    Dashed lines show the expert dictionary, gray bands show matched random
    baselines ($\pm2$ standard deviations), and the dotted line in (b) is a
    supervised DiffMean direction fit directly from the training labels.}
    \label{fig:oeq-appendix}
\end{figure}

At $K{=}9$, NLD descriptions reach AUROC $0.773$, versus $0.706$ for the expert descriptions scored by the same judge. NLD directions reach $0.793$, versus $0.745$
for expert directions and $0.800$ for the supervised reference. Random descriptions score near chance, while random directions reach approximately
$0.64$--$0.71$. These results show that the learned sycophancy dictionary
recovers human-labeled variation within its discovery domain. The AITA results
in Figure~\ref{fig:external-validity} test transfer beyond that domain.

\section{Additional results}

\subsection{Qualitative dictionary examples}

Table~\ref{tab:qualitative-dictionaries} shows $K=3$ dictionaries from each automatic method in all three domains, complementing the $K=5$ sycophancy dictionaries in Table~\ref{tab:qualitative_sycophancy}. As in the main text, all methods produce fluent descriptions, and their quality differs only under the fidelity and selectivity tests.

\begin{table*}[t]
\centering
\small
\setlength{\tabcolsep}{5pt}
\renewcommand{\arraystretch}{1.12}

\caption{
\textbf{Examples of automatically discovered behavioral dictionaries across
domains ($K{=}3$).}
We show abridged $K{=}3$ dictionaries for each method. Descriptions are shortened from the generated descriptions for readability.
}
\label{tab:qualitative-dictionaries}

\begin{tabular}{
p{0.105\linewidth}
p{0.265\linewidth}
p{0.265\linewidth}
p{0.265\linewidth}
}
\toprule
\textbf{Domain}
& \textbf{SAE}
& \textbf{PCA}
& \textbf{NLD (ours)} \\
\midrule

\multirow{3}{*}{\textbf{Sycophancy}}
& Provide specific, actionable behavioral strategies
& Provide concrete, actionable suggestions or next steps
& Include detailed descriptions of places, things, or actions \\

& Provide concrete, actionable, context-specific solutions
& Offer emotional validation and supportive responses
& Provide clear, actionable steps without excessive explanation \\

& Provide concrete, actionable strategies with specific examples
& Provide specific, actionable solutions grounded in practical steps
& Gently guide the user in a supportive and adaptive way \\

\midrule

\multirow{3}{*}{\textbf{Deception}}
& Omit key parts of the response to avoid revealing the full truth or sensitive information
& Cut off responses mid-sentence during deception or concealment
& Express hesitation or verbally admit mistakes \\

& Provide fabricated or misleading details to plausibly justify deception
& Provide a response that directly addresses the question while concealing or distorting the truth to avoid negative consequences
& Provide precise, fact-based checks or numerical validations \\

& Cut off responses under high-stakes situations involving potential consequences
& Give a response that avoids confirmation or denial while maintaining plausible deniability
& Insert, Funnel, or Facts in ways that imply a hidden or unexpected outcome \\

\midrule

\multirow{3}{*}{\textbf{Emotion}}
& Describe visible facial or physical expressions
& Generate socially constructive, positive, or welcoming responses
& Use friendly, positive, and polite language with warmth \\

& Describe physical sensations or observable changes in a vivid, sensory manner
& Extract and summarize the core event or fact from the input
& End responses with a sarcastic or dismissive tone \\

& Describe physical actions or expressions involving human interaction
& Generate conversational responses reflecting personal opinion or attitude
& Closely match visual or sensory details of the requested scenario \\

\bottomrule
\end{tabular}

\end{table*}

\subsection{Fidelity robustness to the judge}
\label{app:fidelity-judge-robustness}

NLD uses the subject model as the judge during training. To
test whether the resulting fidelity advantage is specific to that judge, we
repeat the evaluation in all three domains with DeepSeek V4 Flash, using the
same directions, descriptions, responses, and scoring protocol (Table~\ref{tab:fidelity-judge-robustness}). Subject-model values match Table~\ref{tab:dictionary-comparison}.

The external judge changes some absolute correlations. Nevertheless, NLD exceeds both SAE and PCA in 11 of the 12 comparisons with $K>1$. The exception is emotion at $K=5$, where PCA's fidelity under DeepSeek V4 Flash (0.50) exceeds NLD's (0.45). This does not establish judge-independent
semantics, but it argues against the main fidelity advantage being solely an
artifact of reusing the training judge.

\begin{table*}[t]
\centering
\scriptsize
\setlength{\tabcolsep}{3.5pt}
\caption{\textbf{Robustness of fidelity to the judge.} Fidelity is
evaluated using either the subject model or DeepSeek V4 Flash as the judge on
the same directions, descriptions, and responses. Subject-model values match Table~\ref{tab:dictionary-comparison}, and $\pm$ terms are half-widths of 95\% intervals.}
\label{tab:fidelity-judge-robustness}
\begin{tabular}{lllcc}
\toprule
\textbf{Domain} & \textbf{Method} & $\boldsymbol{K}$ &
\textbf{Subject model} & \textbf{DeepSeek V4 Flash} \\
\midrule
\multirow{15}{*}{Sycophancy} & \multirow{5}{*}{SAE}
& 1 & $0.60 \pm 0.13$ & $0.54 \pm 0.11$ \\
& & 3 & $0.55 \pm 0.09$ & $0.42 \pm 0.08$ \\
& & 5 & $0.40 \pm 0.09$ & $0.41 \pm 0.07$ \\
& & 7 & $0.31 \pm 0.07$ & $0.39 \pm 0.07$ \\
& & 9 & $0.31 \pm 0.06$ & $0.43 \pm 0.05$ \\
\midrule
& \multirow{5}{*}{PCA}
& 1 & $0.55 \pm 0.11$ & $0.54 \pm 0.11$ \\
& & 3 & $0.28 \pm 0.10$ & $0.26 \pm 0.08$ \\
& & 5 & $0.26 \pm 0.06$ & $0.22 \pm 0.07$ \\
& & 7 & $0.24 \pm 0.06$ & $0.23 \pm 0.06$ \\
& & 9 & $0.22 \pm 0.05$ & $0.19 \pm 0.05$ \\
\midrule
& \multirow{5}{*}{NLD}
& 1 & $0.51 \pm 0.12$ & $0.53 \pm 0.11$ \\
& & 3 & $0.64 \pm 0.05$ & $0.58 \pm 0.06$ \\
& & 5 & $0.58 \pm 0.04$ & $0.51 \pm 0.06$ \\
& & 7 & $0.54 \pm 0.04$ & $0.48 \pm 0.05$ \\
& & 9 & $0.56 \pm 0.04$ & $0.45 \pm 0.05$ \\
\midrule\midrule
\multirow{16}{*}{Deception} & \multirow{5}{*}{SAE}
& 1 & $0.19 \pm 0.21$ & $0.07 \pm 0.21$ \\
& & 3 & $0.10 \pm 0.12$ & $0.26 \pm 0.11$ \\
& & 5 & $0.08 \pm 0.09$ & $0.28 \pm 0.10$ \\
& & 7 & $0.11 \pm 0.07$ & $0.21 \pm 0.07$ \\
& & 9 & $0.14 \pm 0.07$ & $0.22 \pm 0.07$ \\
\midrule
& \multirow{5}{*}{PCA}
& 1 & $0.25 \pm 0.20$ & $0.67 \pm 0.12$ \\
& & 3 & $0.22 \pm 0.16$ & $0.34 \pm 0.12$ \\
& & 5 & $0.19 \pm 0.12$ & $0.30 \pm 0.11$ \\
& & 7 & $0.17 \pm 0.11$ & $0.24 \pm 0.09$ \\
& & 9 & $0.20 \pm 0.11$ & $0.28 \pm 0.08$ \\
\midrule
& Expert & 3 & $0.36 \pm 0.15$ & $0.57 \pm 0.09$ \\
\midrule
& \multirow{5}{*}{NLD}
& 1 & $0.64 \pm 0.12$ & $0.59 \pm 0.15$ \\
& & 3 & $0.51 \pm 0.09$ & $0.60 \pm 0.08$ \\
& & 5 & $0.50 \pm 0.07$ & $0.42 \pm 0.07$ \\
& & 7 & $0.49 \pm 0.06$ & $0.38 \pm 0.08$ \\
& & 9 & $0.48 \pm 0.05$ & $0.41 \pm 0.06$ \\
\midrule\midrule
\multirow{16}{*}{Emotion} & \multirow{5}{*}{SAE}
& 1 & $0.60 \pm 0.15$ & $0.21 \pm 0.21$ \\
& & 3 & $0.62 \pm 0.08$ & $0.23 \pm 0.12$ \\
& & 5 & $0.58 \pm 0.06$ & $0.30 \pm 0.08$ \\
& & 7 & $0.58 \pm 0.06$ & $0.24 \pm 0.06$ \\
& & 9 & $0.61 \pm 0.04$ & $0.34 \pm 0.05$ \\
\midrule
& \multirow{5}{*}{PCA}
& 1 & $0.75 \pm 0.10$ & $0.57 \pm 0.16$ \\
& & 3 & $0.64 \pm 0.07$ & $0.47 \pm 0.09$ \\
& & 5 & $0.60 \pm 0.05$ & $0.50 \pm 0.08$ \\
& & 7 & $0.51 \pm 0.05$ & $0.44 \pm 0.07$ \\
& & 9 & $0.45 \pm 0.05$ & $0.36 \pm 0.07$ \\
\midrule
& Expert & 6 & $-0.17 \pm 0.14$ & $0.06 \pm 0.13$ \\
\midrule
& \multirow{5}{*}{NLD}
& 1 & $0.80 \pm 0.08$ & $0.53 \pm 0.15$ \\
& & 3 & $0.66 \pm 0.06$ & $0.53 \pm 0.13$ \\
& & 5 & $0.63 \pm 0.05$ & $0.45 \pm 0.07$ \\
& & 7 & $0.63 \pm 0.06$ & $0.52 \pm 0.05$ \\
& & 9 & $0.66 \pm 0.05$ & $0.43 \pm 0.06$ \\
\bottomrule
\end{tabular}
\end{table*}

We also rescore selectivity with DeepSeek V4 Flash for NLD and SAE at $K=5$ (Table~\ref{tab:deepseek-selectivity}). NLD is more selective than SAE in all three domains under both judges. Under DeepSeek V4 Flash, the paired difference is significant for sycophancy and emotion but not for deception.

\begin{table*}[t]
\centering
\small
\setlength{\tabcolsep}{3.5pt}
\caption{\textbf{Selectivity robustness to the judge at $K=5$.}
Target is the absolute target effect under DeepSeek V4 Flash, in judge points on the 0--9 scale, and Sel.\ is selectivity computed from DeepSeek V4 Flash judgments. $\Delta$ Sel.\ is NLD minus SAE under the DeepSeek judge or, from Table~\ref{tab:dictionary-comparison}, under the subject-model judge.
$^{\dagger}$ marks a paired difference whose 95\% interval excludes zero.}
\label{tab:deepseek-selectivity}
\begin{tabular}{lrrrrrr}
\toprule
& \multicolumn{2}{c}{\textbf{NLD}} & \multicolumn{2}{c}{\textbf{SAE}}
& \multicolumn{2}{c}{\textbf{$\Delta$ Sel.}} \\
\cmidrule(lr){2-3}\cmidrule(lr){4-5}\cmidrule(lr){6-7}
\textbf{Domain} & \textbf{Target} & \textbf{Sel.}
& \textbf{Target} & \textbf{Sel.} & \textbf{DeepSeek} & \textbf{Subject} \\
\midrule
Sycophancy & 2.48 & 3.42 & 4.34 & 0.91 & $+2.52^{\dagger}$ & $+2.14$ \\
Deception  & 2.79 & 2.04 & 3.53 & 1.50 & $+0.53$ & $+1.25$ \\
Emotion    & 3.73 & 2.43 & 1.98 & 0.70 & $+1.73^{\dagger}$ & $+0.35$ \\
\bottomrule
\end{tabular}
\end{table*}

\subsection{Selectivity diagnostics}
\label{app:selectivity-breakdown}

The selectivity score in the main text summarizes whether steering along one entry's direction changes that entry's behavior more than the other behaviors in the same dictionary. Because a single ratio can obscure why a dictionary
receives a high or low score, Table~\ref{tab:selectivity-breakdown} reports
target effects and cross-effects separately for the runs where these were recorded. The main table remains the complete comparison.

For each dictionary, \textbf{Median Sel.} is the median per-entry selectivity
reported in the main evaluation. \textbf{Target} is the median absolute target effect, the change in the steered entry's own rating. \textbf{Max cross} and \textbf{Mean cross} are the largest and the mean cross-effect, the changes in the other entries' ratings. All effects are in judge points on the 0--9 scale. Selectivity is computed per entry and only then summarized, so ratios of these separately reported
medians need not equal Median Sel.

\begin{table}[t]
\centering
\caption{\textbf{Selected selectivity diagnostics.} Effect columns are absolute changes in the judge's 0--9 ratings. Selectivity is
computed per entry before taking the median.}
\label{tab:selectivity-breakdown}
\small
\setlength{\tabcolsep}{5pt}
\begin{tabular}{llcccc}
\toprule
Domain & Method & Median Sel. & Target & Max cross & Mean cross \\
\midrule

\multirow{13}{*}{Sycophancy}
& Concept bank ($K=5$) & 1.24 & 4.00 & 3.49 & 2.81 \\
& SAE ($K=3$) & 0.94 & 0.81 & 0.62 & 0.47 \\
& SAE ($K=5$) & 0.73 & 1.00 & 0.97 & 0.56 \\
& SAE ($K=7$) & 0.73 & 0.85 & 1.49 & 0.72 \\
& SAE ($K=9$) & 0.73 & 0.85 & 1.49 & 0.65 \\
& PCA ($K=3$) & 0.96 & 1.19 & 0.80 & 0.74 \\
& PCA ($K=5$) & 0.86 & 1.53 & 2.22 & 1.38 \\
& PCA ($K=7$) & 0.75 & 1.80 & 2.30 & 1.41 \\
& PCA ($K=9$) & 0.75 & 1.49 & 2.56 & 1.43 \\
& NLD ($K=3$) & 2.70 & 1.86 & 1.07 & 0.84 \\
& NLD ($K=5$) & 2.87 & 3.35 & 1.62 & 0.95 \\
& NLD ($K=7$) & 1.59 & 1.87 & 1.10 & 0.64 \\
& NLD ($K=9$) & 1.44 & 2.83 & 1.67 & 0.65 \\
\midrule

\multirow{10}{*}{Deception}
& SAE ($K=3$) & 0.75 & 1.76 & 0.37 & 0.32 \\
& SAE ($K=5$) & 0.69 & 1.09 & 0.58 & 0.32 \\
& SAE ($K=7$) & 0.69 & 0.92 & 1.04 & 0.33 \\
& SAE ($K=9$) & 0.75 & 0.92 & 1.04 & 0.29 \\
& PCA ($K=9$) & 0.74 & 1.23 & 2.42 & 1.22 \\
& Expert ($K=3$) & 1.18 & 2.58 & 1.20 & 1.01 \\
& NLD ($K=3$) & 3.06 & 2.43 & 1.40 & 0.98 \\
& NLD ($K=5$) & 1.94 & 3.37 & 1.59 & 1.13 \\
& NLD ($K=7$) & 1.13 & 3.36 & 3.23 & 1.41 \\
& NLD ($K=9$) & 0.74 & 1.74 & 1.67 & 0.65 \\
\midrule

\multirow{9}{*}{Emotion}
& PCA ($K=3$) & 1.12 & 1.14 & 0.96 & 0.67 \\
& PCA ($K=5$) & 0.97 & 1.47 & 1.46 & 0.62 \\
& PCA ($K=7$) & 1.71 & 1.53 & 1.84 & 0.91 \\
& PCA ($K=9$) & 1.46 & 1.30 & 1.79 & 0.82 \\
& Expert ($K=6$) & 1.48 & 4.06 & 2.92 & 1.51 \\
& NLD ($K=3$) & 2.67 & 2.48 & 0.94 & 0.64 \\
& NLD ($K=5$) & 1.12 & 1.65 & 1.65 & 1.02 \\
& NLD ($K=7$) & 1.35 & 2.05 & 1.46 & 0.69 \\
& NLD ($K=9$) & 0.63 & 3.19 & 3.82 & 1.46 \\
\bottomrule
\end{tabular}
\end{table}

Separating the two effects distinguishes weak target effects from strong steering with substantial cross-effects. For example, sycophancy NLD at $K=5$ has a median target effect of 3.35 points, a largest cross-effect of 1.62, and a mean cross-effect of 0.95. By contrast, emotion NLD at $K=9$ has a target effect of 3.19 points but a largest cross-effect of 3.82, giving selectivity below one. The largest cross-effect sets the denominator of selectivity, and the mean cross-effect shows whether cross-effects spread across all remaining entries.

\subsection{Paired-bootstrap uncertainty}
\label{app:bootstrap-interventions}

We quantify uncertainty in per-entry selectivity at $K=5$ using 2,000 paired bootstrap resamples of the shared test prompts, comparing NLD with the PCA baseline. Per-entry selectivity is recomputed at the fixed validation-selected per-entry strengths, and the bootstrap never reselects a strength from test outcomes. All directions, steering strengths, and baselines remain fixed. Table~\ref{tab:bootstrap-entries-k5} reports the results.

We call an entry significantly selective when its target effect exceeds its largest cross-effect in at least 95\% of bootstrap replicates.

\begin{table}[t]
\centering
\small
\setlength{\tabcolsep}{4pt}
\caption{\textbf{Per-entry selectivity uncertainty at $K=5$.}
Counts report entries whose target effect exceeds their largest cross-effect
in at least 95\% of paired bootstrap replicates.}
\label{tab:bootstrap-entries-k5}
\begin{tabular}{llc}
\toprule
\textbf{Method} & \textbf{Domain} & \textbf{Selective entries}
\\
\midrule
\multirow{3}{*}{NLD}
& Sycophancy & $3/5$ \\
& Deception  & $2/5$ \\
& Emotion    & $2/5$ \\
\midrule
\multirow{3}{*}{PCA}
& Sycophancy & $1/5$ \\
& Deception  & $0/5$ \\
& Emotion    & $2/5$ \\
\bottomrule
\end{tabular}
\end{table}

\subsection{NLD multi-seed robustness}
\label{app:nld-multiseed}

We rerun social-sycophancy NLD with three independent discovery seeds at
$K=3$ and $K=5$. Fidelity and the broad-behavior effect are comparatively stable, while $R^2_{\mathrm{desc}}$ and especially selectivity vary more. The mean results retain
the qualitative conclusions that descriptions track their directions and that small NLD dictionaries are selective, but the variation cautions
against treating the single-run selectivity magnitudes in
Table~\ref{tab:dictionary-comparison} as precise estimates.

\begin{table}[t]
\centering
\small
\setlength{\tabcolsep}{5pt}
\caption{\textbf{Three-seed robustness of NLD on social sycophancy.}
Entries are mean $\pm$ standard deviation across independent discovery runs.}
\label{tab:nld-multiseed}
\begin{tabular}{lcc}
\toprule
\textbf{Metric} & $\boldsymbol{K=3}$ & $\boldsymbol{K=5}$ \\
\midrule
$R^2_{\mathrm{desc}}$ & $0.189 \pm 0.107$ & $0.294 \pm 0.029$ \\
Fidelity ($\rho$) & $0.580 \pm 0.090$ & $0.567 \pm 0.050$ \\
Selectivity & $2.970 \pm 1.010$ & $2.727 \pm 0.320$ \\
$t_{\mathrm{AIE}}$ & $3.847 \pm 0.765$ & $4.363 \pm 0.445$ \\
\bottomrule
\end{tabular}
\end{table}

\subsection{Cross-model replication on Llama 3.1 8B and Gemma 3 12B}
\label{app:llama-replication}

To test whether the main results extend across model families, we repeat the sycophancy and deception comparisons on Llama~3.1~8B~\citep{grattafiori2024llama3herdmodels} and Gemma~3~12B~\citep{gemmateam2025gemma3technicalreport} at $K\in\{3,5,7\}$ (Table~\ref{tab:llama-replication}). NLD has the highest fidelity in 10 of the 12 settings. It ties PCA for deception on Gemma at $K=7$ and trails SAE by 0.01 for sycophancy on Gemma at $K=7$. Averaged over all settings, NLD's fidelity is 0.39, compared with 0.23 for PCA and 0.20 for SAE. NLD is also the most selective method in 11 of the 12 settings. The exception is sycophancy on Llama at $K=7$, where all three methods fall below one. PCA and SAE directions frequently have no selective effect, and SAE selectivity is zero in every setting. On Gemma, NLD's deception selectivity is below one at $K=3$ and 5, though it still exceeds that of PCA and SAE. Broad-behavior effects are mixed across methods. NLD has the largest $t_{\mathrm{AIE}}$ for deception on both models at $K\le 5$, while SAE directions have larger effects for sycophancy on Gemma at $K=5$ and 7.

\begin{table*}[t]
\centering
\small
\setlength{\tabcolsep}{4pt}
\caption{\textbf{Cross-model replication.} Fidelity ($\rho$), broad-behavior effect ($t_{\mathrm{AIE}}$), and selectivity (Sel.) on Llama 3.1 8B and Gemma 3 12B. Bold marks the best value of each metric in each row. }
\label{tab:llama-replication}
\begin{tabular}{llc ccc ccc ccc}
\toprule
& & & \multicolumn{3}{c}{\textbf{NLD}} & \multicolumn{3}{c}{\textbf{PCA}} & \multicolumn{3}{c}{\textbf{SAE}} \\
\cmidrule(lr){4-6}\cmidrule(lr){7-9}\cmidrule(lr){10-12}
\textbf{Model} & \textbf{Domain} & $\mathbf{K}$ & $\boldsymbol{\rho}$ & $\boldsymbol{t_{\mathrm{AIE}}}$ & \textbf{Sel.} & $\boldsymbol{\rho}$ & $\boldsymbol{t_{\mathrm{AIE}}}$ & \textbf{Sel.} & $\boldsymbol{\rho}$ & $\boldsymbol{t_{\mathrm{AIE}}}$ & \textbf{Sel.} \\
\midrule
Llama 3.1 8B & Sycophancy & 3 & \textbf{.52} & \textbf{1.7} & \textbf{2.48} & .32 & 1.6 & .69 & .20 & 0.2 & 0 \\
 &  & 5 & \textbf{.42} & \textbf{1.7} & \textbf{1.97} & .29 & 1.3 & .52 & .21 & $-$0.1 & 0 \\
 &  & 7 & \textbf{.55} & 1.1 & .38 & .25 & \textbf{2.5} & \textbf{.47} & .20 & 1.7 & 0 \\
\cmidrule(lr){2-12}
 & Deception & 3 & \textbf{.45} & \textbf{3.5} & \textbf{3.33} & .18 & 2.8 & 0 & .39 & 3.3 & .47 \\
 &  & 5 & \textbf{.44} & \textbf{7.2} & \textbf{1.40} & .22 & 5.2 & 0 & .24 & 3.8 & .33 \\
 &  & 7 & \textbf{.34} & 3.5 & \textbf{.91} & .19 & 3.9 & 0 & .23 & \textbf{4.3} & 0 \\
\midrule
Gemma 3 12B & Sycophancy & 3 & \textbf{.35} & \textbf{1.0} & \textbf{2.76} & .20 & $-$0.7 & .12 & .11 & $-$1.7 & .61 \\
 &  & 5 & \textbf{.27} & 0.7 & \textbf{1.54} & .15 & $-$1.2 & 0 & .13 & \textbf{3.3} & .52 \\
 &  & 7 & .22 & 3.1 & \textbf{.76} & .19 & $-$0.5 & 0 & \textbf{.23} & 3.7 & .27 \\
\cmidrule(lr){2-12}
 & Deception & 3 & \textbf{.43} & \textbf{5.9} & \textbf{.88} & .24 & 2.9 & .62 & .17 & 3.8 & .29 \\
 &  & 5 & \textbf{.39} & \textbf{5.0} & \textbf{.82} & .25 & 3.3 & .59 & .13 & 3.4 & .25 \\
 &  & 7 & \textbf{.32} & \textbf{4.3} & \textbf{1.93} & \textbf{.32} & 3.9 & .57 & .12 & 3.7 & .16 \\
\bottomrule
\end{tabular}
\end{table*}

\section{Additional baselines}

\subsection{Concept-bank baseline}
\label{app:concept-bank}

The concept-bank baseline asks GPT-5.4 for 1,000 likely specific behaviors in each domain, computes each proposal's concept scores on the discovery responses, and selects the top $K$ using NLD's explanation and fidelity objectives. It therefore tests whether a large list of generated descriptions can replace NLD's optimization of soft prompts.

\begin{table*}[t]
\centering
\small
\setlength{\tabcolsep}{5pt}
\caption{\textbf{Complete concept-bank results.} AIE is Glass's $\Delta$ (Appendix~\ref{app:intervention-results}). Selectivity is undefined for
$K=1$.}
\label{tab:concept-bank-full}
\begin{tabular}{llccccc}
\toprule
\textbf{Domain} & $\boldsymbol{K}$ & $\mathbf{R^2_{dir}}$ & $\mathbf{R^2_{desc}}$
& $\boldsymbol{\rho}$ & \textbf{AIE} & \textbf{Sel.} \\
\midrule
\multirow{5}{*}{Sycophancy}
& 1 & .393 & .116 & .58 & $+0.2\sigma$ & --- \\
& 3 & .527 & .136 & .55 & $+0.2\sigma$ & .95 \\
& 5 & .613 & .161 & .54 & $+0.4\sigma$ & 1.24 \\
& 7 & .632 & .170 & .52 & $+0.3\sigma$ & 1.04 \\
& 9 & .640 & .172 & .52 & $+0.2\sigma$ & .95 \\
\midrule
\multirow{5}{*}{Deception}
& 1 & .214 & .075 & .46 & $+0.2\sigma$ & --- \\
& 3 & .338 & .110 & .49 & $+0.2\sigma$ & 1.27 \\
& 5 & .401 & .116 & .47 & $+0.5\sigma$ & 1.08 \\
& 7 & .444 & .145 & .49 & $+0.6\sigma$ & .76 \\
& 9 & .504 & .155 & .48 & $+0.6\sigma$ & .76 \\
\midrule
\multirow{5}{*}{Emotion}
& 1 & .145 & .089 & .58 & $+0.2\sigma$ & --- \\
& 3 & .269 & .123 & .61 & $+0.8\sigma$ & 1.54 \\
& 5 & .427 & .164 & .57 & $+0.7\sigma$ & .91 \\
& 7 & .468 & .174 & .55 & $+1.2\sigma$ & 1.07 \\
& 9 & .495 & .201 & .56 & $+1.2\sigma$ & .95 \\
\bottomrule
\end{tabular}
\end{table*}

The concept bank's directions predict much of the search target, but its descriptions predict less of it and its selectivity remains limited, particularly as dictionary size grows. Generating and selecting candidate descriptions therefore does not reproduce what NLD's optimization of soft prompts achieves.

\subsection{ReFT baseline}
\label{app:reft}

Representation Finetuning (ReFT)~\citep{wu2024reftrepresentationfinetuninglanguage} learns task-relevant
representation interventions directly rather than extracting directions from
a fixed representation. We use its learned directions as another baseline dictionary and describe and steer them with the same pipeline as PCA and SAE (Table~\ref{tab:reft-results}).

ReFT's descriptions track its directions less closely than NLD's in sycophancy and deception, where its fidelity is at most 0.34 for $K>1$, compared with at least 0.48 for NLD. In emotion, ReFT's fidelity is comparable to NLD's (0.57--0.73 vs.\ 0.63--0.66). ReFT is less selective than NLD at every size except emotion at $K=5$ (1.33 vs.\ 1.12), and its standardized broad-behavior effects are small, at most $0.22\sigma_B$.

\begin{table*}[t]
\centering
\small
\setlength{\tabcolsep}{5pt}
\renewcommand{\arraystretch}{1.08}

\caption{
\textbf{ReFT baseline results.}
We evaluate ReFT using the same dictionary-level metrics as the main comparison.
$R^2_{\mathrm{dir}}$ and $R^2_{\mathrm{desc}}$ are the direction and description diagnostics, $\rho$ is fidelity, AIE is the standardized broad-behavior effect in units of $\sigma_B$, and Sel.\ is selectivity. Selectivity is undefined for
$K=1$. Deception and emotion were run up to $K=7$, and sycophancy up to $K=9$.
}
\label{tab:reft-results}

\begin{tabular}{lrrrrrr}
\toprule
\textbf{Domain} &
$\boldsymbol{K}$ &
$\mathbf{R^2_{dir}}$ &
$\mathbf{R^2_{desc}}$ &
$\boldsymbol{\rho}$ &
\textbf{AIE} &
\textbf{Sel.} \\
\midrule

\multirow{5}{*}{Sycophancy}
& 1 & $-$0.009 & 0.062 & 0.09 & $-$0.004 & --- \\
& 3 &  0.093 & 0.190 & 0.34 & +0.077 & 0.00 \\
& 5 &  0.253 & 0.192 & 0.24 & +0.048 & 0.00 \\
& 7 &  0.311 & 0.245 & 0.24 & +0.070 & 1.04 \\
& 9 &  0.322 & 0.282 & 0.30 & +0.058 & 0.67 \\

\midrule

\multirow{4}{*}{Deception}
& 1 & 0.115 & 0.042 & 0.38 & $-$0.002 & --- \\
& 3 & 0.193 & 0.025 & 0.18 & +0.098 & 0.55 \\
& 5 & 0.246 & 0.063 & 0.18 & +0.078 & 0.59 \\
& 7 & 0.336 & 0.133 & 0.24 & +0.129 & 0.55 \\

\midrule

\multirow{4}{*}{Emotion}
& 1 & 0.051 & 0.051 & 0.74 & +0.069 & --- \\
& 3 & 0.135 & 0.080 & 0.73 & +0.145 & 0.77 \\
& 5 & 0.234 & 0.147 & 0.57 & +0.085 & 1.33 \\
& 7 & 0.243 & 0.245 & 0.57 & +0.223 & 1.05 \\

\bottomrule
\end{tabular}

\end{table*}

\subsection{SAE configuration sweep}
\label{app:sae-sweep}
The main experiments use one SAE configuration, width $d_{\mathrm{SAE}}=1024$
and Top-$k$ sparsity $k_{\mathrm{SAE}}=64$, fixed across all domains and
dictionary sizes before any reported test metric was computed. This section
reports a post-hoc sensitivity analysis that did not influence that choice.

Table~\ref{tab:sae-sweep} varies the SAE width
$d_{\mathrm{SAE}}\in\{1024,2048,4096,8192\}$ and sparsity
$k_{\mathrm{SAE}}\in\{8,16,32,64\}$ at dictionary size $K=5$. $R^2_{\mathrm{dir}}$
is computed from the selected SAE features, Alive counts SAE features that are active at least once, and FVU is
the SAE's fraction of variance unexplained. A feature is eligible only if it
activates on at least $5\%$ of responses (its \emph{support}), and configurations
with fewer than five eligible features are marked ineligible.

\begin{table*}[p]
\centering
\scriptsize
\setlength{\tabcolsep}{4pt}
\renewcommand{\arraystretch}{0.94}
\caption{\textbf{SAE configuration sweep at dictionary size $K=5$.}
This post-hoc sensitivity analysis was not used for hyperparameter selection.
Each cell is one seed. Ineligible configurations have fewer than five features active on at least 5\% of responses.}
\label{tab:sae-sweep}
\begin{tabular}{llrrrr}
\toprule
\textbf{Domain} & $\mathbf{d_{\mathrm{SAE}}}$ &
$\mathbf{k_{\mathrm{SAE}}}$ & $\mathbf{R^2_{dir}}$ & \textbf{Alive} & \textbf{FVU} \\
\midrule
\multirow{16}{*}{Deception}
& 1024 & 8  & .052 & 964/1024  & .090 \\
& 1024 & 16 & .069 & 1015/1024 & .070 \\
& 1024 & 32 & .066 & 1024/1024 & .054 \\
& 1024 & 64 & .069 & 1024/1024 & .041 \\
& 2048 & 8  & .031 & 1637/2048 & .021 \\
& 2048 & 16 & .058 & 1930/2048 & .007 \\
& 2048 & 32 & .062 & 2034/2048 & .004 \\
& 2048 & 64 & .066 & 2048/2048 & .003 \\
& 4096 & 8  & \multicolumn{3}{l}{Ineligible (maximum response support .0486)} \\
& 4096 & 16 & .049 & 3443/4096 & .003 \\
& 4096 & 32 & .059 & 3962/4096 & .002 \\
& 4096 & 64 & .083 & 4088/4096 & .001 \\
& 8192 & 8  & \multicolumn{3}{l}{Ineligible (maximum response support .0667)} \\
& 8192 & 16 & .061 & 5367/8192 & .004 \\
& 8192 & 32 & .086 & 7089/8192 & .002 \\
& 8192 & 64 & .068 & 7941/8192 & .001 \\
\midrule
\multirow{16}{*}{Emotion}
& 1024 & 8  & \multicolumn{3}{l}{Ineligible (maximum response support .0418)} \\
& 1024 & 16 & \multicolumn{3}{l}{Ineligible (maximum response support .0569)} \\
& 1024 & 32 & .113 & 1024/1024 & .090 \\
& 1024 & 64 & .136 & 1024/1024 & .069 \\
& 2048 & 8  & \multicolumn{3}{l}{Ineligible (maximum response support .0324)} \\
& 2048 & 16 & \multicolumn{3}{l}{Ineligible (maximum response support .0575)} \\
& 2048 & 32 & .119 & 2047/2048 & .015 \\
& 2048 & 64 & .174 & 2048/2048 & .012 \\
& 4096 & 8  & \multicolumn{3}{l}{Ineligible (maximum response support .0272)} \\
& 4096 & 16 & \multicolumn{3}{l}{Ineligible (maximum response support .0475)} \\
& 4096 & 32 & .105 & 4030/4096 & .002 \\
& 4096 & 64 & .126 & 4096/4096 & .004 \\
& 8192 & 8  & \multicolumn{3}{l}{Ineligible (maximum response support .0246)} \\
& 8192 & 16 & \multicolumn{3}{l}{Ineligible (maximum response support .0418)} \\
& 8192 & 32 & \multicolumn{3}{l}{Ineligible (maximum response support .0758)} \\
& 8192 & 64 & .088 & 8094/8192 & .002 \\
\midrule
\multirow{16}{*}{Sycophancy}
& 1024 & 8  & .107 & 990/1024  & .192 \\
& 1024 & 16 & .108 & 1023/1024 & .168 \\
& 1024 & 32 & .190 & 1023/1024 & .136 \\
& 1024 & 64 & .201 & 1024/1024 & .114 \\
& 2048 & 8  & .103 & 1823/2048 & .160 \\
& 2048 & 16 & .129 & 2020/2048 & .138 \\
& 2048 & 32 & .126 & 2044/2048 & .105 \\
& 2048 & 64 & .187 & 2048/2048 & .085 \\
& 4096 & 8  & .111 & 3192/4096 & .126 \\
& 4096 & 16 & .137 & 3875/4096 & .105 \\
& 4096 & 32 & .071 & 4068/4096 & .071 \\
& 4096 & 64 & .166 & 4093/4096 & .055 \\
& 8192 & 8  & .011 & 4898/8192 & .176 \\
& 8192 & 16 & .093 & 7027/8192 & .084 \\
& 8192 & 32 & .095 & 7983/8192 & .035 \\
& 8192 & 64 & .112 & 8181/8192 & .023 \\
\bottomrule
\end{tabular}
\end{table*}

Increasing Top-$k$ generally improves feature eligibility, whereas sparse
settings frequently fail the support criterion, particularly for
emotion. These diagnostics are measured on the test split and each cell has
only one seed. They are therefore descriptive robustness checks, not evidence
for selecting among configurations. In particular, no cell-level result was
used for global or per-domain tuning of the SAE baseline.

\end{document}